\pdfoutput=1
\documentclass{article}

\usepackage{microtype}
\usepackage{graphicx}
\usepackage{subcaption}
\usepackage{booktabs}
\usepackage{array}
\usepackage{multirow}
\usepackage{placeins}
\usepackage{hyperref}

\usepackage[preprint]{icml2027}
\hypersetup{
  pdftitle={Unbiased Permanent Estimation via Wavefront Belief Propagation},
  pdfauthor={Zehao Chen, Guojun Liu},
  pdfsubject={Preprint}
}

\usepackage{amsmath}
\usepackage{amssymb}
\usepackage{mathtools}
\usepackage{amsthm}
\usepackage[capitalize,noabbrev]{cleveref}

\theoremstyle{plain}
\newtheorem{theorem}{Theorem}[section]
\newtheorem{proposition}[theorem]{Proposition}

\theoremstyle{definition}

\theoremstyle{remark}
\newtheorem{remark}[theorem]{Remark}

\newcommand{\wfsis}{Wavefront SIS}
\newcommand{\wfgone}{Wavefront ($\gamma{=}1$)}
\newcommand{\wfgthree}{Wavefront ($\gamma{=}3/4$)}
\newcommand{\wfhyb}{Wavefront (Hybrid)}
\newcommand{\per}{\operatorname{per}}
\newcommand{\KL}{D_{\mathrm{KL}}}
\newcommand{\E}{\mathbb{E}}
\newcommand{\R}{\mathbb{R}}
\newcommand{\calP}{\mathcal{P}}
\newcommand{\calM}{\mathcal{M}}
\newcommand{\calF}{\mathcal{F}}
\newcommand{\bgamma}{\boldsymbol{\gamma}}
\newcommand{\tblfont}{\fontsize{8}{9.6}\selectfont}

\icmltitlerunning{Unbiased Permanent Estimation via Wavefront Belief Propagation}

\begin{document}

\twocolumn[
  \icmltitle{Unbiased Permanent Estimation via Wavefront Belief Propagation}

  \icmlsetsymbol{equal}{*}

  \begin{icmlauthorlist}
    \icmlauthor{Zehao Chen}{hit}
    \icmlauthor{Guojun Liu}{hit}
  \end{icmlauthorlist}

  \icmlaffiliation{hit}{Harbin Institute of Technology}
  \icmlcorrespondingauthor{Zehao Chen}{darx1024@gmail.com}

  \icmlkeywords{Sequential Importance Sampling, Matrix Permanent, Fractional Bethe Free Energy, Belief Propagation, Bipartite Matching, Bayesian Evidence}

  \vskip 0.3in
]

\printAffiliationsAndNotice{}

\begin{abstract}
Inference over one-to-one correspondences requires computing matrix permanents and joint matching probabilities.
Sequential importance sampling (SIS) provides unbiased permanent estimates, but proposal errors compound across sequential decisions.
Belief propagation (BP) captures multi-hop matching constraints, yet repeatedly solving BP after each deletion is computationally expensive.
We introduce \wfsis{}, which reuses cavity messages across decisions and locally repairs them around deleted vertices.
To stabilize inference on heterogeneous graph structures, we develop a Bregman-centered fractional Bethe objective with edge-local reweighting and establish its convexity and fixed-point characterization.
Defensive importance weighting preserves unbiasedness independently of BP convergence.
\wfsis{} reduces the projected cost of reaching $1\%$ relative standard error by $3.9\times$ over AWF on 25 SuiteSparse active cores and $11\times$ on 32 mixed held-out matrices.
On a real-world matching task at $n{=}28$, \wfsis{} achieves a $16.8\times$ speedup over exact subset dynamic programming with a log-evidence MAE of $0.0104$\,nat, and scales to $n{=}40$, where exact subset dynamic programming becomes impractical.
\end{abstract}

\section{Introduction}
\label{sec:intro}

When matching $n$ noisy observations one-to-one against $n$ known identities, a point estimate of the assignment leaves two inference questions unanswered.
Comparing candidate generative models requires the marginal likelihood---summing nonnegative weights over all feasible one-to-one matchings defines the \#P-hard matrix permanent \citep{valiant1979complexity}---while quantifying joint uncertainty over an ambiguous pair requires the posterior probability that observation $i$ matches identity $j$ and observation $k$ matches identity $\ell$.
This same computational core underlies 3D biological landmark registration (\S\ref{sec:bio}), multi-target tracking \citep{kuck2019adapart}, and shuffled regression \citep{slawski2019linear}.

Sequential importance sampling (SIS) delivers both quantities in one run: its mean importance weight estimates the permanent without bias and its weighted matchings consistently estimate arbitrary joint probabilities, whereas variational relaxations \citep{mena2018gumbel,vontobel2013bethe,mena2020sinkhorn} incur signed evidence bias and return only marginals, and discrete MCMC \citep{zanella2020informed} omits the normalizing constant.
The price of SIS is variance: proposal errors compound multiplicatively across $n$ steps, so efficiency hinges on how closely each step's proposal tracks the exact conditional.

Yet multi-hop Bethe approximations have rarely entered scalable unbiased permanent samplers.
Sparse samplers \citep{beichl1999approximating,elbek2026awf} rely on Sinkhorn scalings blind to cycle coupling, whereas Bethe belief propagation (BP) captures multi-hop coupling yet has largely served as a biased deterministic approximation \citep{huang2009approximating,vontobel2013bethe,chertkov2013approximating,anari2021fractional}.
Placing BP inside SIS faces three obstacles:
(1)~globally re-solving BP after every deletion is too slow;
(2)~loopy BP may oscillate or fail to converge; and
(3)~fixed fractional weights are fragile across topologies---standard Bethe ($\gamma{=}1$) degrades on weighted short cycles, whereas uniform fractional reweighting ($\gamma{<}1$) biases long-cycle cores.

\begin{figure*}[t]
  \centering
  \includegraphics[width=\textwidth]{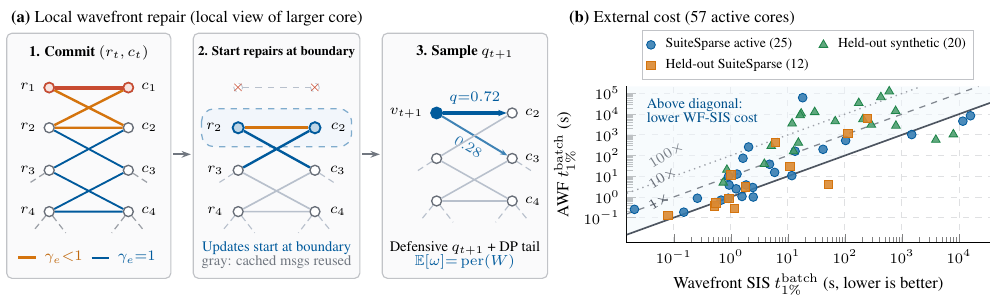}
  \caption{\textbf{Local message repair and projected cost relative to AWF.}
  \textbf{(a)}~Local view of an active core: after committing $(r_t, c_t)$, message updates start at the deletion boundary while cached gray messages are reused (orange: $\gamma_e{<}1$; blue: $\gamma_e{=}1$), followed by defensive sampling from $q_{t+1}$ (\S\ref{sec:method}).
  \textbf{(b)}~Cross-batch projected $1\%$ relative-error cost $t_{1\%}^{\mathrm{batch}}$ ($16$ interleaved batches) of official AWF vs.\ \wfsis{} across all $57$ active cores ($25$ SuiteSparse + $32$ held-out; \wfsis{} wins $43/57$, dashed/dotted lines mark $10\times$/$100\times$, \Cref{tab:main}).}
  \label{fig:overview}
\end{figure*}

Our central observation is that committing one edge in a sparse graph perturbs BP messages primarily near the two deleted vertices (\S\ref{sec:ablation}).
\wfsis{} carries messages along each trajectory so updates start at the deletion boundary (\Cref{fig:overview}a), applies edge-specific fractional reweighting on short-cycle pockets, and mixes with a small defensive weight so permanent estimation stays unbiased regardless of BP convergence.

\paragraph{Contributions.}
\begin{enumerate}
  \item \textbf{Wavefront SIS and unbiased estimation.} Carrying cavity-BP messages across sequential deletions and starting repairs at the deletion boundary preserves exact-support unbiasedness independently of BP convergence (\S\ref{sec:wf-contract}) and lowers projected cost relative to AWF and Local Sinkhorn across real and synthetic active cores (\S\ref{sec:external}--\S\ref{sec:ablation}).
  \item \textbf{Edge-specific reweighting and its theoretical properties.} A Bregman-centered fractional Bethe objective guided by four-cycle participation yields global convexity, a tight heterogeneous curvature lower bound, and constant-free square-root fixed points (\S\ref{sec:bregman}--\S\ref{sec:routing}), evaluated alongside exact-truth calibration audits and explicit failure modes (\S\ref{sec:external}--\S\ref{sec:bio}).
\end{enumerate}

\section{Related Work}
\label{sec:related}

\paragraph{Sequential Importance Sampling and Dynamic Belief Propagation.}
Because polynomial-time permanent MCMC carries large constants in practice \citep{jerrum2004polynomial}, sequential importance samplers have been developed in parallel since \citet{rasmussen1994approximating} and the Sinkhorn dimer sampler \citep{beichl1999approximating}.
AdaPart \citep{kuck2019adapart} adaptively partitions the matching space for exact rejection sampling, while DeepNIS \citep{harviainen2024deepnis} guides SIS with nesting upper bounds to obtain accuracy guarantees; in our experiments, DeepNIS excels on compact blocks ($m_c \le 48$) and narrow-band or grid graphs via exact-DP tables, yet degrades or yields zero valid completions on larger irregular sparse cores (\Cref{tab:app-deepnis-boundary}).
For large sparse graphs, AWF \citep{elbek2026awf} pairs Dulmage--Mendelsohn (DM) pruning \citep{dulmage1958coverings} with 2-hop Local Sinkhorn; we retain DM pruning while replacing Local Sinkhorn with localized cavity BP.
Unlike Residual BP \citep{elidan2006residual} on a fixed graph or single-pass EPIS-BN \citep{yuan2006importance}, \wfsis{} carries messages across sequential edge deletions and DM pruning steps, starting updates at the deletion boundary.

\paragraph{Other Approaches to Inference over Matchings.}
\citet{huang2009approximating} and \citet{vontobel2013bethe} formalized the Bethe permanent ($\gamma{=}1$) and its lower bound \citep{gurvits2011unleashing} alongside Br\`egman's upper bound \citep{bregman1973certain}; \citet{chertkov2013approximating} studied matrix-dependent fractional parameters and \citet{anari2021fractional} proved the $\gamma{=}1/2$ upper bound.
We formulate a Bregman-centered edge-local objective purely to drive an SIS proposal.
Alternative inference tools include block or Zanella matching MCMC \citep{volkovs2012efficient,zanella2020informed}, Gumbel--Sinkhorn relaxations \citep{mena2018gumbel,mena2020sinkhorn}, \#SAT counters such as Ganak \citep{sharma2019ganak} (Appendix~\ref{app:smc}), and degree-2 contraction \citep{powell2020computing}, which we incorporate at the root with exact probability accounting.

\section{Wavefront SIS}
\label{sec:method}

Let $W \in \R_{\ge 0}^{n\times n}$ have nonempty matching support $\calM(W) = \{\pi \in S_n : w(\pi) = \prod_{i=1}^n W_{i,\pi(i)} > 0\}$, posterior $P(\pi) = w(\pi)/Z$, and permanent $Z = \per(W) > 0$.
The zero-variance sequential proposal at pivot $v_t$ is $p_t^\star(u \mid H_{t-1}) \propto W_{v_t, u}\,\per(W_{t,\setminus\{v_t,u\}})$; \Cref{alg:wfsis} summarizes the full \wfsis{} loop approximating $p_t^\star$ with localized cavity BP down to exact subset-DP tail $m_t \le K$ (default $K{=}12$).

\subsection{Local Message Repair and Unbiasedness}
\label{sec:wf-contract}

\begin{figure}[t]
  \centering
  \includegraphics[width=\columnwidth]{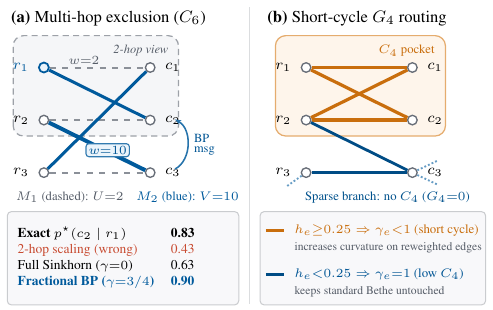}
  \caption{\textbf{Matching constraints and short-cycle reweighting.}
  \textbf{(a)}~Candidate proposals before preprocessing on a weighted $C_6$ with matching weight products $U{=}2$ and $V{=}10$: 2-hop scaling ($0.43$) and Full Sinkhorn ($0.63$) under-weight the exact $0.83$ branch, whereas fractional cavity BP ($\gamma{=}3/4$, the closest discrete tier to the exact $\gamma{=}2/3$ from \Cref{app:evencycle}) yields $0.90$.
  \textbf{(b)}~Edge-local $G_4$ routing sets $\gamma_e{<}1$ where $h_e{=}\sqrt{G_4(e)} \ge 0.25$ and keeps standard Bethe ($\gamma_e{=}1$) where $h_e < 0.25$ (including 4-cycle-free edges).}
  \label{fig:intuition}
\end{figure}

Local Sinkhorn renormalizes only 2-hop sums and therefore misses multi-hop matching exclusion across weighted cycles (\Cref{fig:intuition}a: on a weighted $C_6$, 2-hop scaling places only $0.43$ probability on the true $0.83$ branch because the dominant $w{=}10$ edge lies 3 hops away).
Cavity BP maintains directed messages $(a_{ij}, b_{ij})$ on each edge $e=(i,j)$, tracking each endpoint's remaining matching weight with $e$ removed so that multi-hop competition propagates cleanly around cycles.
Because deleting $(r_t, c_t)$ leaves the graph unchanged away from its boundary, seeding a bounded FIFO queue with deleted and newly pruned endpoints repairs messages outward like a \emph{wavefront} while reusing cached messages everywhere else (\Cref{fig:overview}a), stopping once relative updates fall below $\tau{=}0.05$ or relaxed edges hit $B_t = \max(32, 4|E_t|)$.

\begin{algorithm}[t]
\caption{Wavefront Sequential Importance Sampling (\wfsis{})}
\label{alg:wfsis}
\begin{algorithmic}[1]
  \STATE {\bfseries Input:} $W \in \R_{\ge 0}^{n\times n}$, tail $K{=}12$, $\varepsilon{=}0.005$ (Appendix~\ref{app:protocol}).
  \STATE $\textsc{Preprocess}(W)$: root DM split and exact deg-1/2 contractions onto LIFO stack $\mathcal{S}$ (exact accounting).
  \FOR{each active core $B^{(c)}$ ($m_c > K$)}
    \STATE Sinkhorn-balance $B^{(c)}$ and find a witness matching.
    \STATE Score short cycles via $G_4(e)$ and assign $\gamma_e$ via \eqref{eq:g4-route} (\S\ref{sec:routing}).
    \STATE Iterate \eqref{eq:fp} (\S\ref{sec:bregman}) to tolerance or sweep cap for $(a^{(0)}, b^{(0)})$.
  \ENDFOR
  \FOR{trajectory $s = 1, \dots, S$}
    \STATE Set $\log Q \leftarrow 0$; initialize messages from $(a^{(0)}, b^{(0)})$.
    \WHILE{active dimension $m_t > K$}
      \STATE Pick lowest-index min-degree $v_t$; if $\deg_t(v_t) = 0$, set $\omega_s \leftarrow 0$ and continue to next $s$.
      \STATE Form $q_t$ via \eqref{eq:defensive} from cavity scores $B_e b_e f_e$ (or $B_e a_e f_e$, \S\ref{sec:bregman}); sample $u_t \sim q_t$, $\log Q \mathrel{+}= \log q_t(u_t)$.
      \STATE Delete $(r_t, c_t)$, run incremental DM when triggered, and queue boundary endpoints.
      \STATE Relax queued vertices via \eqref{eq:fp} until relative shift $\le \tau$ or work hits $B_t$ (Alg.~\ref{alg:wf-repair}, Appendix~\ref{app:protocol}).
    \ENDWHILE
    \STATE Solve $m_t \le K$ tail via exact DP: if $Z_{\mathrm{tail}}{=}0$, set $\omega_s \leftarrow 0$ and continue; else sample tail, expand $\mathcal{S}$, add tail/expansion log-probs to $\log Q$, and set $\omega_s \leftarrow \exp(\log w(M_s) - \log Q)$.
  \ENDFOR
  \STATE {\bfseries Return} unbiased $\hat{Z} = S^{-1}\sum_{s=1}^S \omega_s$ and weighted matchings $\{(M_s, \omega_s)\}_{s=1}^S$.
\end{algorithmic}
\end{algorithm}

To guarantee exact support even if loopy BP oscillates or stops early, every active step ($m_t > K$) mixes the cavity-BP estimate $\hat{p}_t$ defensively with normalized local edge weights ($\varepsilon{=}0.005$):
\begin{equation}
  \medmuskip=1.5mu\thickmuskip=2mu
  q_t(u{\mid}H_{t-1}) = (1{-}\varepsilon)\hat{p}_t(u{\mid}H_{t-1}) + \varepsilon\frac{B_{e_u}}{\sum_{u'{\in}N_t(v_t)}\!B_{e_{u'}}}.
  \label{eq:defensive}
\end{equation}

\begin{proposition}[Exact-Support Unbiasedness]
\label{prop:unbiased}
Under any deterministic $\calF_t$-measurable message update, finite work cap $B_t$, and incremental DM pruning paired with \eqref{eq:defensive} ($\varepsilon > 0$) and exact root preprocessing, every matching $M \in \calM(W)$ has a unique canonical trajectory with $Q(M) > 0$, independently of BP convergence, clipping, or early termination.
Hence $\hat{Z} = S^{-1}\sum_{s=1}^S \omega_s$ is unbiased ($\E[\hat{Z}] = \per(W)$), self-normalized importance sampling consistently estimates $P(M)$, and $\log Q(M)$ supports deterministic replay.
\end{proposition}

\paragraph{Preprocessing and Computational Cost.}
Unconditionally, each wavefront message-repair step performs at most $B_t + \Delta_t - 1$ directed edge relaxations (max degree $\Delta_t$), independently of BP convergence (\Cref{prop:app-work}, Appendix~\ref{app:proofs}).
Finite-budget locality on large cores is verified empirically in \S\ref{sec:ablation}, while scaling equivariance and the stepwise $\chi^2$ variance bound appear in Appendix~\ref{app:proofs}.
$\textsc{Preprocess}(W)$ (\Cref{alg:wfsis}) applies root DM splitting interleaved with exact degree-1 eliminations and degree-2 contractions onto $\mathcal{S}$ (zero conditional variance, Appendix~\ref{app:proofs}), solves $m \le K$ blocks via exact DP, and Sinkhorn-balances remaining \emph{active cores} ($m > K$) with a witness matching.

\subsection{A Bregman-Centered Fractional Bethe Objective}
\label{sec:bregman}

On high-girth sparse cores, standard Bethe ($\gamma{=}1$) is well calibrated, so altering it globally inflates variance.
On isolated even cycles, however, standard Bethe loses strict convexity regardless of edge weights on a fixed support, and on strongly weighted loopy graphs standard BP readily oscillates or saturates.
Lowering $\gamma_e \in [0, 1)$ increases curvature along feasible directions that change the marginal of edge $e$ (\Cref{thm:bregman}).
We use the four-cycle score in \S\ref{sec:routing} to select these edges and keep $\gamma_e{=}1$ on the remaining edges.
\S\ref{sec:ablation} examines the separate effects of reweighting and numerical message damping.

On the matching polytope $\calP(B) = \{\beta \in [0,1]^E : \sum_{e \ni v} \beta_e = 1\;\forall v\}$ (tangent space $T\calP(B) = \{\delta \in \R^E : \sum_{e \ni v} \delta_e = 0\;\forall v\}$), the scalar fractional Bethe free energy $F_\gamma(\beta) = \sum_{e \in E} \big[\beta_e \log(\beta_e/B_e) - \gamma(1{-}\beta_e)\log(1{-}\beta_e)\big]$ \citep{vontobel2013bethe,chertkov2013approximating} interpolates between Sinkhorn ($\gamma{=}0$) and Bethe ($\gamma{=}1$).
On any isolated even cycle $C_{2m}$ ($m \ge 2$) with alternating products $U, V > 0$, minimizing $F_\gamma$ ($\gamma < 1$) gives $\log\frac{p_\gamma^\star}{1-p_\gamma^\star} = \frac{1}{m(1-\gamma)}\log\frac{U}{V}$ \citep{chertkov2013approximating}, matching exact marginals for all $U, V > 0$ iff $\gamma_{\mathrm{exact}}(C_{2m}) = 1 - 1/m$ (\Cref{app:evencycle})---motivating $\gamma_e \in \{1, 3/4, 1/2\}$ for long cycles, $C_8$, and $C_4$.

Edge-wise counting numbers and sufficient convexity conditions were formulated by \citet[\S VIII, Def.~57, Thm.~60]{vontobel2013bethe}.
Promoting $\gamma$ to heterogeneous $\bgamma = (\gamma_e)_{e \in E} \in [0, 1]^E$ directly inside $F_\gamma$, however, adds an edge-dependent gradient constant $+\gamma_e$ that vertex multipliers cannot absorb whenever $\gamma_{ij}$ is not additive ($u_i + v_j$), rescaling rare edges by $e^{1-\gamma_e}$ as $\beta_e \to 0$ and injecting exponential multipliers into inner updates.
Replacing $(1{-}\beta_e)\log(1{-}\beta_e)$ with the Bregman divergence $\KL(1{-}\beta_e \parallel 1) := (1{-}\beta_e)\log(1{-}\beta_e) + \beta_e$ zeros the linear slope at $\beta_e{=}0$:
\begin{equation}
  F_{\bgamma}^{\mathrm{Breg}}(\beta) = \sum_{e \in E}\!\left[\beta_e \log\frac{\beta_e}{B_e} - \gamma_e\,\KL(1{-}\beta_e \parallel 1)\right].
  \label{eq:fbreg}
\end{equation}
For scalar $\gamma_e \equiv \gamma$, $F_\gamma^{\mathrm{Breg}} = F_\gamma - \gamma m$ on $\calP(B)$ with unchanged minimizers.
Under heterogeneous $\bgamma$, Bregman centering removes the edge-dependent linear offset in the gradient; \Cref{thm:bregman} establishes the resulting global convexity, tight curvature lower bound, and constant-free square-root fixed points, while \Cref{prop:unbiased} ensures that the SIS permanent estimator remains unbiased.

\begin{theorem}[Bregman Edge-Local Fractional Bethe]
\label{thm:bregman}
For any positive-support matrix $B$ and arbitrary $\bgamma \in [0, 1]^E$:

\smallskip\noindent\textbf{(a) Global Convexity \& Tight Curvature.}
For every $\beta \in \operatorname{int}(\calP(B))$ and $\delta \in T\calP(B)$,
\begin{equation}
  \delta^\top \nabla^2 F_{\bgamma}^{\mathrm{Breg}}(\beta)\,\delta
  \ge \sum_{e \in E}\frac{(1{-}\gamma_e)\delta_e^2}{1{-}\beta_e}
  \ge \sum_{e \in E}(1{-}\gamma_e)\delta_e^2.
  \label{eq:sharp-curv}
\end{equation}
The first bound is tight on $C_4$ with $\bgamma = (1, \frac{1}{2}, \frac{1}{2}, 1)$, whereas scalar $\gamma_e \equiv \gamma$ satisfies $2(1{-}\gamma)\|\delta\|_2^2$ (Appendix~\ref{app:proofs}).

\smallskip\noindent\textbf{(b) First-Order Linear-Offset Removal.}
Under heterogeneous $\bgamma$, $F_{\bgamma}^{\mathrm{Breg}}$ is a distinct convex objective with gradient $\partial_{\beta_e} F_{\bgamma}^{\mathrm{Breg}}(\beta) = \log(\beta_e/B_e) + 1 + \gamma_e\log(1{-}\beta_e)$, removing the uncentered $+\gamma_e$ offset as $\beta_e \to 0$ without altering permanent unbiasedness (\Cref{prop:unbiased}).

\smallskip\noindent\textbf{(c) Constant-Free KKT Fixed Points.}
Let $t_e := 1 + B_e a_e b_e$ and $f_e(t_e) := t_e^{-(1-\gamma_e)/2}$. Every positive fixed point $(a, b) \in \R_{>0}^{2|E|}$ of
\begin{equation}
  a_{ij} = \frac{f_{ij}}{\sum_{k \neq j} B_{ik} b_{ik} f_{ik}}, \qquad
  b_{ij} = \frac{f_{ij}}{\sum_{\ell \neq i} B_{\ell j} a_{\ell j} f_{\ell j}}
  \label{eq:fp}
\end{equation}
induces an interior KKT minimizer $\beta_e = \frac{B_e a_e b_e}{1+B_e a_e b_e} \in (0, 1)$ of $F_{\bgamma}^{\mathrm{Breg}}$ on $\calP(B)$ (satisfying $\beta_{ij}(1{-}\beta_{ij})^{\gamma_{ij}} = B_{ij}/(R_i C_j)$); conversely, every interior KKT minimizer is realized by a positive fixed point $(a, b)$ of \eqref{eq:fp}.
\end{theorem}

For $\gamma_e \in \{1, 3/4, 1/2\}$, $f_e(t_e)$ requires only hardware square roots without inner \texttt{exp}/\texttt{log} calls (counts in Appendix~\ref{app:protocol}; concrete $2\times 2$ offset removal example in \Cref{rem:zerocurv}).

\subsection{Edge Reweighting Based on Short Cycles}
\label{sec:routing}

To assign $\gamma_e$ without dataset-specific tuning, we compute a four-step cycle score on the balanced root graph $B$ measuring weighted 4-cycle participation around edge $e$ (\Cref{fig:intuition}b): the return probability of a 4-step non-backtracking walk starting along $e$ equals $1$ on an isolated 4-cycle, decays as $O(d^{-2})$ on unweighted dense graphs, and vanishes on 4-cycle-free cores.
With non-backtracking kernel $P_{(i\to j),(j\to k)} = B_{kj}/\sum_{\ell \neq i} B_{\ell j}$ (and column analog), $G_4(e) := (P^4)_{\vec{e},\vec{e}} \in [0, 1]$ is computed once at the root in $O(\min(\sum_i\binom{d_i}{2}, \sum_j\binom{d_j}{2}))$ nonnegative operations via 2-hop wedges.
Setting $h_e := \min(1, \sqrt{G_4(e)})$, we assign $\gamma_e$ via cutpoints fixed before held-out evaluation:
\begin{equation}
  \gamma_e =
  \begin{cases}
    1/2 & \text{if } h_e \ge 0.75, \\
    3/4 & \text{if } 0.25 \le h_e < 0.75, \\
    1   & \text{if } h_e < 0.25.
  \end{cases}
  \label{eq:g4-route}
\end{equation}
Since $G_4(e)$ probes 4-cycle return mass while $\gamma{=}3/4$ calibrates $C_8$, \eqref{eq:g4-route} is a geometric heuristic rather than an exact spectral law; we keep $0.25/0.75$ fixed across all benchmarks and evaluate its trade-offs and failure modes in \S\ref{sec:exp}.

\section{Experiments}
\label{sec:exp}

Our experiments evaluate three questions:
\textbf{Q1 (\S\ref{sec:external}):} How does \wfsis{} compare with AWF, Local Sinkhorn, and DeepNIS in projected cost and actual RMSE--wall-clock curves?
\textbf{Q2 (\S\ref{sec:ablation}--\S\ref{sec:internal}):} What drives the efficiency gains, and where does edge-specific reweighting trade off or fail?
\textbf{Q3 (\S\ref{sec:bio}):} How accurately does \wfsis{} calibrate log-evidence and joint probabilities on real 3D landmark registration problems?

\subsection{Experimental Setup}
\label{sec:protocol}

\begin{figure*}[t]
  \centering
  \includegraphics[width=\textwidth]{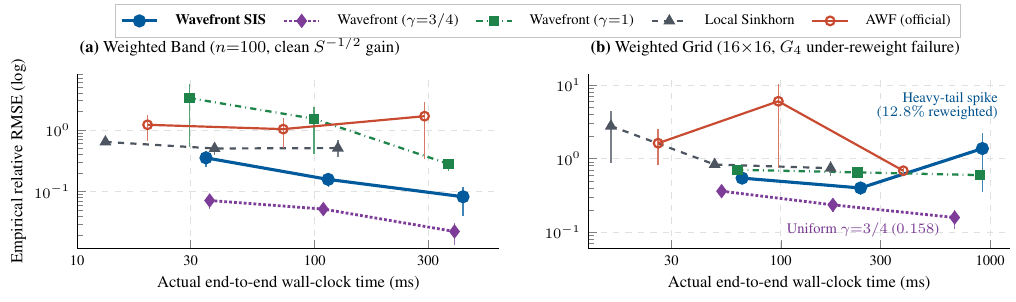}
  \caption{\textbf{Relative RMSE versus wall-clock time on exact-truth weighted graphs.} Empirical relative RMSE of $\hat{Z}/Z - 1$ ($R{=}24$ interleaved replicates, $95\%$ bootstrap CIs, no variance extrapolation) across $S \in \{128, 512, 2048\}$. \textbf{(a)}~Weighted Band ($n{=}100, \sigma{=}1.0$): \wfsis{} and uniform $\gamma{=}3/4$ decay at $S^{-1/2}$ well below $\gamma{=}1$, Local Sinkhorn, and AWF. \textbf{(b)}~Failure case on Weighted Grid ($16{\times}16$): reweighting only $12.8\%$ of edges exposes \wfsis{} to a $1.37$ heavy-tail spike at $S{=}2048$, while uniform $\gamma{=}3/4$ reaches $0.16$ (third graph and full values in \Cref{tab:app-rmse-wall}).}
  \label{fig:rmse-main}
\end{figure*}

\paragraph{Evaluation Metrics.}
Where exact permanents are intractable, we measure projected wall-clock cost to reach $1\%$ relative standard error ($t_{1\%}$, lower is better)---extrapolating runtime and empirical variance via $10^4 = 1/0.01^2$---explicitly distinguished from actual empirical relative RMSE against exact permanents (\S\ref{sec:external}, \Cref{fig:rmse-main}).
Against external binaries outputting only batch estimates $\log \hat{Z}_r$, all methods use cross-batch projected cost
\[
  t_{1\%}^{\mathrm{batch}} = \bar{t}_{\mathrm{init}} + \max\!\big(1, 10^4\,\widehat{\mathrm{CV}}^2_{\mathrm{batch}}\big)\bar{t}_{\mathrm{batch}}
\]
over $R \in \{16, 32\}$ interleaved batches.
For equal-engine internal ablations observing all $S$ weights $\omega_s$, with $\mathrm{ESS} = (\sum_{s=1}^S \omega_s)^2 / \sum_{s=1}^S \omega_s^2 \in [1, S]$, we compute pooled projected cost
\[
  t_{1\%}^{\mathrm{ESS}} = t_{\mathrm{init}} + \max\!\big(1, 10^4(S/\mathrm{ESS} - 1)\big)\bar{t}_{\mathrm{traj}}.
\]
Native C++17 benchmarks run single-threaded on dedicated cores with randomized arm interleaving (\Cref{tab:app-repro}).
Aggregate 95\% CIs use 5{,}000 matrix-level bootstrap resamples; cluster bootstrap grouping binary/weighted SuiteSparse twins (or shared sparsity supports) preserves every significance conclusion (\Cref{tab:app-cluster-ci}).

\paragraph{Benchmark Suites.}
We evaluate two disjoint suites (never pooled for internal totals): \textbf{Main~89} ($30$ synthetic, $31$ SuiteSparse with $25$ active cores and $6$ root-solved, $16$ exact-truth bands/grids, and $12$ high-girth $n{\le}1000$ graphs) and \textbf{Held-Out~32} ($20$ unseen synthetic and $12$ unseen SuiteSparse from $10$ base matrices, evaluated with fixed cutpoints), with external active-core tests on their $57$-matrix union ($51$ base clusters; \Cref{tab:app-repro}).
Real matrices come from SuiteSparse \citep{davis2011suitesparse}; exact permanents use sliding-window DP and Kasteleyn determinants \citep{kasteleyn1967graph}.

\paragraph{Baselines and Ablations.}
Externally, we compare \wfsis{} against official C++17 \textbf{AWF} (\citealp{elbek2026awf}, \texttt{local\_threshold}), equal-backend \textbf{Local Sinkhorn}, and \textbf{DeepNIS} (\citealp{harviainen2024deepnis}; verbatim official and audited $\mathrm{EPS}{=}0$ builds on a 16-matrix moderate-scale boundary suite, \Cref{tab:app-deepnis-boundary}).
Internally, we compare against three fractional-reweighting ablations on the identical wavefront engine---\textbf{\wfgone{}}, \textbf{\wfgthree{}}, and \textbf{\wfhyb{}} (root fallback to $\gamma{=}1/2$ if $\gamma{=}1$ fails)---plus \textbf{Uncentered $G_4$} and a coarse \textbf{Block Switch}.

\begin{table}[t]
\centering
\caption{\textbf{Projected cost of reaching $1\%$ relative standard error across external benchmarks.} Geometric-mean ratio $t_{1\%}^{\mathrm{batch}}(\text{baseline})/t_{1\%}^{\mathrm{batch}}(\text{\wfsis{}})$ ($>1$ favors \wfsis{}, $16$ interleaved batches), matrix-level $95\%$ bootstrap CIs (cluster CIs in \Cref{tab:app-cluster-ci}), and wins out of $N$. Held-out matrices comprise $20$ new seeds from the $5$ synthetic families and $12$ unseen SuiteSparse matrices. Bold: CI excludes $1$.}
\label{tab:main}
\tblfont
\setlength{\tabcolsep}{2.0pt}
\begin{tabular}{@{}lccc@{}}
\toprule
 & & vs.\ AWF & vs.\ Local Sinkhorn \\
Benchmark Suite & $N$ & [95\% CI]\,(Wins/$N$) & [95\% CI]\,(Wins/$N$) \\
\midrule
\textbf{SuiteSparse Active} & \textbf{25} & \textbf{3.85$\times$}\,[\textbf{1.91,\,8.93}]\,(18) & \textbf{2.16$\times$}\,[\textbf{1.18,\,4.49}]\,(19) \\
\hspace{0.45em}Binary Active & 21 & \textbf{2.23$\times$}\,[\textbf{1.33,\,3.88}]\,(14) & 1.32$\times$\,[0.89,\,1.95]\,(15) \\
\hspace{0.45em}Weighted Active & 4 & \textbf{68.6$\times$}\,[\textbf{7.14,\,809}]\,(4) & \textbf{28.2$\times$}\,[\textbf{3.24,\,370}]\,(4) \\
\midrule
\textbf{Held-Out Suite} & \textbf{32} & \textbf{11.2$\times$}\,[\textbf{4.66,\,26.9}]\,(25) & \textbf{7.62$\times$}\,[\textbf{3.54,\,16.3}]\,(27) \\
\hspace{0.45em}Synthetic 5-Family & 20 & \textbf{29.2$\times$}\,[\textbf{9.83,\,76.6}]\,(18) & \textbf{17.1$\times$}\,[\textbf{6.88,\,39.4}]\,(18) \\
\hspace{0.45em}Unseen SuiteSparse & 12 & 2.28$\times$\,[0.80,\,6.71]\,(7) & 1.98$\times$\,[0.69,\,6.03]\,(9) \\
\hspace{0.9em}Binary & 8 & 1.38$\times$\,[0.69,\,2.92]\,(4) & 1.26$\times$\,[0.68,\,2.10]\,(6) \\
\hspace{0.9em}Weighted & 4 & 6.23$\times$\,[0.34,\,44.9]\,(3) & 4.82$\times$\,[0.20,\,74.1]\,(3) \\
\bottomrule
\end{tabular}
\par\vspace{2pt}
\raggedright\tblfont Note: Including 6 root-solved SuiteSparse matrices (all 31): $8.31\times$ $[3.44, 22.9]$ vs.\ AWF ($24/31$) and $1.86\times$ $[1.14, 3.39]$ vs.\ Local Sinkhorn ($22/31$).
\end{table}

\subsection{Accuracy and Computational Cost}
\label{sec:external}

\begin{figure*}[t]
  \centering
  \includegraphics[width=\textwidth]{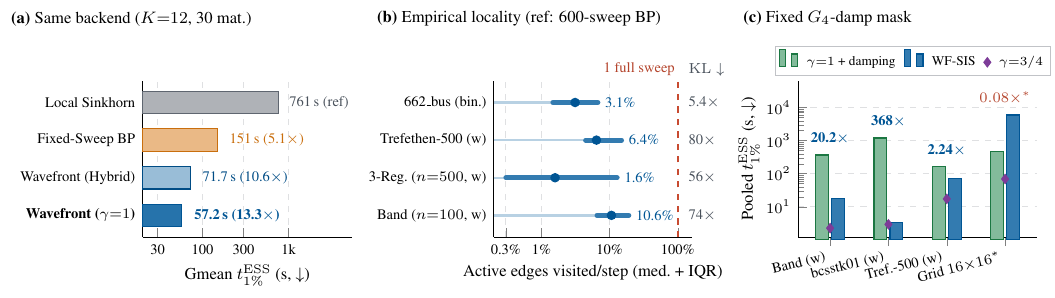}
  \caption{\textbf{Effects of local repair, reweighting, and damping.}
  \textbf{(a)}~Same Numba backend ($K{=}12$, $30$ synthetic matrices, no Bregman stabilizer): pooled $t_{1\%}^{\mathrm{ESS}}$ vs.\ Local Sinkhorn (parentheses: speedup; Fixed-Sweep BP shares the update budget; \Cref{tab:app-numba}).
  \textbf{(b)}~Per-step active-edge visit fraction (median/IQR vs.\ $100\%$ sweep) and next-pivot KL drop relative to stale un-repaired messages (reference: 600-sweep full BP; \Cref{tab:app-locality}).
  \textbf{(c)}~Fixed $G_4$-damping mask: fractional reweighting beats $\gamma{=}1{+}\text{damping}$ on three weighted graphs but is $12.5\times$ slower ($0.08\times^*$) on Weighted Grid ($16{\times}16$); diamonds show uniform $\gamma{=}3/4$, the cheapest of the three plotted variants on all four graphs but $93\times$ slower than \wfsis{} on high-girth \texttt{d3\_n500} (\Cref{tab:app-decouple}).}
  \label{fig:mech}
\end{figure*}

Across all 57 active cores (\Cref{tab:main}, \Cref{fig:overview}b), replacing 2-hop Local Sinkhorn with wavefront cavity BP cuts projected $1\%$ cost by $3.9\times$ over official AWF on 25 SuiteSparse active cores and by $11\times$ on the 32-matrix held-out suite without retuning $0.25/0.75$.
Against equal-backend Local Sinkhorn, the margin is much larger on weighted active cores ($28.2\times$) than on binary active cores ($1.32\times$, CI spanning~$1$).
On weighted cycles, 2-hop scaling miscalibrates multi-hop log-odds, whereas cavity BP propagates exclusion around the cycle (\Cref{fig:intuition}a).

\paragraph{Error versus Runtime.}
To verify accuracy--time scaling without variance extrapolation, \Cref{fig:rmse-main} plots empirical relative RMSE against actual wall-clock time across $S \in \{128, 512, 2048\}$ ($R{=}24$ interleaved replicates; Weighted Band ($n{=}100, \sigma{=}1.5$) in \Cref{tab:app-rmse-wall}).
On both weighted bands, \wfsis{} and \wfgthree{} exhibit clean $S^{-1/2}$ decay well below \wfgone{}, Local Sinkhorn, and AWF, and their cross-batch $t_{1\%}^{\mathrm{batch}}$ agrees within $1\%$--$10\%$ with the exact-truth-RMSE-based projected cost $t_{1\%}^{\mathrm{RMSE}} = \bar{t}_{\mathrm{init}} + \max(1, (\mathrm{RMSE}/0.01)^2)\bar{t}_{\mathrm{batch}}$ (five-method rank correlation $\rho{=}1.00$ on both bands; $\rho{=}0.90$ on the grid).
Conversely, \Cref{fig:rmse-main}(b) documents an observed failure on Weighted Grid ($16{\times}16$): reweighting only $12.8\%$ of edges leaves \wfsis{} exposed to a heavy-tail spike at $S{=}2048$ (RMSE reaching $1.37$), whereas uniform \wfgthree{} converges steadily down to $0.16$.

On heavy-tailed graphs without exact permanents, verifiable lower bounds reveal severe finite-run underestimation \citep{chatterjee2018sample}: official AWF stays at least $103.4$\,nat below an explicit matching bound on 3-Regular ($n{=}1000$, w) (across $112$ batches of all five policies) and at least $24.0$\,nat below the Gurvits--Bethe bound on tomography (weighted) ($32/32$ batches), whereas \wfsis{} clears both bounds on every batch.
Clearing a lower bound is a necessary rather than sufficient check; complete bound audits and independent SMC cross-verification appear in Appendix~\ref{app:smc}.

\paragraph{Comparison with DeepNIS.}
Across 16 moderate-scale matrices ($n{=}32$--$250$, \Cref{tab:app-deepnis-boundary}), \wfsis{} outperforms official and audited ($\mathrm{EPS}{=}0$) DeepNIS by $6.8\times$--$8.8\times$ in total projected cost across finite SuiteSparse active cores ($3.9\times$--$5.2\times$ sampling-only; $11.4\times$--$15.6\times$ on binary cores), while DeepNIS returns $0\%$ completions on gre\_115 and $n{=}250$ sparse cores.
Conversely, DeepNIS excels on compact weighted blocks ($m_c \le 48$) and narrow-band or grid graphs via its $J{=}16$ exact-DP table.

\subsection{Sources of Efficiency Gains}
\label{sec:ablation}

\paragraph{Isolating the Effect of Local Repair.}
\Cref{fig:mech}(a) compares Local Sinkhorn, equal-budget Fixed-Sweep BP, and wavefront variants on $30$ synthetic matrices under the identical Numba backend at $K{=}12$ (\Cref{tab:app-numba}).
Pure local scheduling cuts projected cost by $2.10\times$--$2.63\times$ relative to Fixed-Sweep BP; relative to equal-backend Local Sinkhorn, the $10.6\times$--$13.3\times$ speedup reflects the joint gain of cavity-BP proposals and local repair, whereas a separate $K{=}0$ data-structure compacting control accounts for only $1.22\times$.
On $n{=}16$ exact oracle trajectories (\Cref{tab:app-oracle}), \wfsis{} also achieves the lowest bulk KL among 12 proposals.

\paragraph{Locality of Message Updates.}
\Cref{fig:mech}(b) measures visited edge fractions and next-pivot proposal accuracy across $32$ trajectories per graph on four large cores ($2{,}784$--$15{,}584$ steps/graph, \Cref{tab:app-locality}).
The median step relaxes only $1.6\%$--$10.6\%$ of active edges (mean $5.5\%$--$18.5\%$, vs.\ $100\%$ for one full sweep).
Relative to a 600-sweep full-graph BP reference, marginal shifts $|\Delta\beta_e|$ decay by $7.6\times$ to $>10^8\times$ from $d{=}1$ to $d{\ge}5$, and wavefront repair lowers next-pivot proposal KL by $5.4\times$--$80\times$ vs.\ stale messages; disconnected components on 662\_bus (binary) provide a background-drift diagnostic (median $|\Delta\log(ab)|{=}0.014$).

\paragraph{Reweighting and Message Damping.}
Because $G_4$-selected edges apply both Bregman fractional reweighting ($\gamma_e{<}1$) and $1/2$ log-domain numerical message damping, \Cref{fig:mech}(c) reports a $6$-arm factorial ablation at identical update budgets across six graphs (\Cref{tab:app-decouple}) to isolate the two effects.
Holding the $G_4$ damping mask fixed, switching from $\gamma{\equiv}1$ to fractional reweighting cuts cost by $2.24\times$--$368\times$ on three cyclic weighted graphs, but raises cost on Weighted Grid ($16{\times}16$) from $478$\,s to $5{,}960$\,s ($12.5\times$ slower, where uniform \wfgthree{} reaches $69.1$\,s).
Expanding numerical message damping globally yields a secondary boost on cyclic weighted matrices but sharply slows 4-cycle-free and high-girth sparse cores, motivating our restriction of damping to $G_4$-selected edges (\Cref{tab:app-decouple}).

\subsection{Reweighting Across Graph Topologies}
\label{sec:internal}

\begin{table}[t]
\centering
\caption{\textbf{Average and worst-case performance of reweighting strategies on the $89$-matrix development suite.} Geometric-mean $t_{1\%}^{\mathrm{ESS}}(\text{method})/t_{1\%}^{\mathrm{ESS}}(\text{WF-SIS})$ ($^\dagger$: $95\%$ CI excludes $1$); p90 and Max divide each matrix's cost by the six-method minimum (bold: column minima). Uncentered $G_4$ omits Bregman centering; Block Switch sets $\gamma{=}3/4$ on any block having an edge with $h_e{\ge}0.25$. For the three Wavefront variants, the aggregate 95\% CIs across all $32$ held-out matrices include $1$ (\Cref{fig:app-internal}b).}
\label{tab:internal-89}
\tblfont
\setlength{\tabcolsep}{3.0pt}
\begin{tabular}{@{}lcrr@{}}
\toprule
Method & 89 Main vs.\ WF-SIS [95\% CI] & p90 ($\downarrow$) & Max ($\downarrow$) \\
\midrule
WF-SIS & 1.00$\times$ (ref) & \textbf{5.50$\times$} & \textbf{49.2$\times$} \\
\wfgone{} & 1.35$\times^\dagger$ [1.08, 1.75] & 29.9$\times$ & 1{,}051$\times$ \\
\wfgthree{} & 1.64$\times^\dagger$ [1.20, 2.24] & 14.0$\times$ & 86.8$\times$ \\
\wfhyb{} & 1.18$\times$ [0.98, 1.42] & 8.85$\times$ & 60.7$\times$ \\
Uncentered $G_4$ & 0.99$\times$ [0.83, 1.17] & 7.25$\times$ & 102$\times$ \\
Block Switch & 0.99$\times$ [0.77, 1.28] & 7.53$\times$ & 86.8$\times$ \\
\bottomrule
\end{tabular}
\end{table}

\Cref{tab:internal-89} (per-regime profiles in \Cref{fig:app-internal,tab:app-89}) evaluates $G_4$-routed Bregman reweighting as a cross-topology trade-off without dataset-specific tuning.
Fixed scalars degrade on opposite regimes---\wfgone{} on weighted short cycles, \wfgthree{} on long-cycle cores---whereas \wfsis{} outperforms both fixed endpoints on the 89-matrix suite (preserved under cluster bootstrap, \Cref{tab:app-cluster-ci}) and attains the lowest $\text{p90}$ and worst-case projected-cost degradation across all six methods.
Permuting the assigned $\gamma_e$ tiers randomly across edges while keeping per-block tier counts identical raises projected cost by $9.5\times$--$120\times$ across five cyclic graphs while leaving zero-reweight Trefethen-500 (binary) unchanged (\Cref{tab:app-shuf}); on those five cyclic graphs, however, uniform \wfgthree{} achieves the lowest cost overall.

Compared with Uncentered $G_4$, Bregman centering matches geometric mean while eliminating exponential multipliers and halving worst-case tail degradation (\Cref{tab:internal-89}).
Compared with a coarse Block Switch (uniform \wfgthree{} if any edge has $h_e \ge 0.25$), \wfsis{} achieves parity on Main~89, lowers both $\text{p90}$ and $\max$, and avoids severe regressions on large random $d$-regular graphs where stray 4-cycles follow a constant-mean Poisson law \citep{bollobas1980probabilistic,wormald1981asymptotic,mckay2004short}, whereas Block Switch wins on homogeneous cyclic graphs such as Weighted Grid ($16{\times}16$) and two unseen weighted SuiteSparse matrices (\Cref{tab:app-switch,tab:app-ho-weighted}).

\section{Application to 3D Landmark Registration}
\label{sec:bio}

We next apply \wfsis{} to registering 3D positions and RGB fluorescence channels of six real \emph{C.~elegans} NeuroPAL head point clouds \citep{yemini2021neuropal} against a reference atlas \citep{mena2020sinkhorn}.
Under a fixed Gaussian registration model, we first extract $n{\in}\{14, 20\}$ landmark subgraphs over $12$ registration settings ($4$ scales $\times$ $3$ axial shifts; $72$ settings per size) so exact $O(n 2^n)$ subset DP supplies ground-truth log-evidence and 2-neuron joint probabilities, and then scale to $n{=}28$ and $n{=}40$.

\begin{table}[t]
\centering
\caption{\textbf{Accuracy and runtime on NeuroPAL landmark data ($n{=}20$).} Calibration across $72$ settings ($6$ worms $\times$ $4$ scales $\times$ $3$ axial shifts; full rows and $n{=}14$ in \Cref{tab:app-bio20-full,tab:app-bio14}). Exact DP is faster at $n{=}20$ ($26.9$\,ms/setting) and supplies ground truth; this table audits calibration, while runtime crossover occurs by $n{=}28$ (\Cref{tab:app-bio28}). Signed and MAE measure log-evidence error (nat); Joint MAE ($\times 10^{-2}$) measures 2-neuron posterior error; ms/set is median wall-clock time; $K$ is the DP tail threshold; WF-SIS denotes \wfsis{}. Zanella-TI uses $50\times$ transitions ($614{,}400$/setting, $33$ rungs) to match WF-SIS ($K{=}12$) runtime. Bold: best approximate method per group.}
\label{tab:neuropal}
\tblfont
\setlength{\tabcolsep}{2.7pt}
\begin{tabular}{@{}lrrrr@{}}
\toprule
 & \multicolumn{2}{c}{Log-ev.\ (nat)} & Joint ($10^{-2}$) & \\
\cmidrule(lr){2-3}\cmidrule(lr){4-4}
Method ($n{=}20$) & Signed & MAE & MAE & ms/set \\
\midrule
Exact DP (truth) & 0.000 & 0.0000 & 0.00 & 26.9 \\
\midrule
WF-SIS ($K{=}12$) & $+0.001$ & \textbf{0.0032} & \textbf{0.64} & 1{,}024 \\
WF-SIS ($K{=}0$) & $+0.000$ & 0.0293 & 1.57 & 53.8 \\
Local Sinkh.\ ($K{=}12$) & $-0.003$ & 0.0110 & 0.74 & 1{,}004 \\
Local Sinkh.\ ($K{=}0$) & $-0.002$ & 0.0256 & 0.94 & \textbf{52.6} \\
\midrule
Sinkhorn (F0) & $+3.559$ & 3.5589 & n/a & \textbf{5.9} \\
Bethe (F1) & $-0.697$ & \textbf{0.6967} & n/a & 25.9 \\
\midrule
Zanella-TI (33r) & $-1.795$ & 1.7952 & 4.57 & 1{,}167 \\
\bottomrule
\end{tabular}
\end{table}

\Cref{tab:neuropal} summarizes $n{=}20$, where $K{=}12$ executes at most eight sequential steps ($33/72$ settings remain 20-dimensional active cores after preprocessing; full diagnostics in \Cref{fig:app-bio-full}, Appendix~\ref{app:bio}).
At $K{=}12$, \wfsis{} cuts log-evidence MAE by $3.5\times$ over Local Sinkhorn, recovers all six exact-DP registration settings, and closely tracks exact joint probabilities along $y{=}x$.
By contrast, deterministic Sinkhorn free energy (F0) and Bethe free energy (F1) incur large opposite-signed bias without providing joint probabilities, and equal-wall $50\times$-step Zanella-TI retains substantial negative bias and assigns probability $0$ to a near-certain joint event.
Under purely sequential $K{=}0$ (${\sim}20\times$ faster), \wfsis{} halves MAE at $n{=}14$ (\Cref{tab:app-bio14}) and achieves smaller error than Local Sinkhorn on $44/72$ settings at $n{=}20$ (median ESS $52.6\%$ vs.\ $44.3\%$), yet two high-shift outliers raise its mean MAE to $0.0293$ vs.\ $0.0256$\,nat; adding the exact DP tail ($K{=}12$) reverses the ranking to $0.0032$ vs.\ $0.0110$\,nat.

\paragraph{Scaling to Larger Instances.}
At $n{=}28$ (\Cref{tab:app-bio28}), exact full-Gaussian DP rises to $13.0$\,s/setting---already $16.8\times$ slower than \wfsis{} ($K{=}12$, exact MAE $0.0104$\,nat, $3.5\times$ below Local Sinkhorn) and $121\times$ slower than purely sequential $K{=}0$.
At $n{=}40$, where exact subset DP becomes impractical (\Cref{tab:app-bio40}), \wfsis{} maintains a median ESS of $64.0\%$ and a median cross-batch SE of $0.0226$\,nat, compared with $21.6\%$ and $0.0545$\,nat for Local Sinkhorn; all four SIS variants satisfy the certified Gurvits--Bethe lower bound across all $72$ settings, whereas Zanella-TI falls below it on $47/72$ settings despite using $1.36\times$ the runtime of \wfsis{}.

\section{Limitations and Conclusion}
\label{sec:limits}

\paragraph{Limitations.}
\wfsis{} targets sparse-to-moderate density, and near-complete weighted graphs remain untested in our benchmarks.
Fixed 4-cycle cutpoints ($0.25/0.75$ in \eqref{eq:g4-route}) under-reweight homogeneous medium-cycle graphs such as Weighted Grid ($16{\times}16$), where reweighting only $12.8\%$ of edges fails to prevent heavy-tail spikes (\Cref{fig:rmse-main}b, \Cref{tab:app-rmse-wall,tab:app-decouple}); adapting thresholds to higher-order cycles is an open direction.
Finally, on frustrated heavy-tailed graphs such as tomography (weighted), open-loop SIS still exhibits $22\times$ inter-run dispersion, where closed-loop SMC (Appendix~\ref{app:smc}) is steadier.

\paragraph{Conclusion.}
\wfsis{} brings multi-hop Bethe belief propagation into unbiased sparse permanent estimation by locally repairing cavity messages around each edge deletion while defensive weighting preserves unbiasedness.
Paired with $G_4$-routed Bregman reweighting, it substantially cuts projected cost over AWF and Local Sinkhorn across real and synthetic cores, matches actual RMSE--wall-clock scaling on weighted bands, and calibrates evidence and joint events on real biological subgraphs.
Observed limits on homogeneous weighted grids and frustrated heavy-tailed graphs motivate higher-order cycle routing and closed-loop resampling.

\section*{AI Use Statement}
In this work, we used generative AI tools to discuss alternative algorithmic designs and assist with experimental setup, implementation, code review, and debugging; AI agents also monitored experiment runs and reported execution status. For manuscript preparation, generative AI tools assisted with drafting and language polishing. All AI-assisted outputs, code modifications, and research claims were independently examined, validated, and experimentally tested by the authors, who take full responsibility for the final content and artifacts of this work.

\section*{Impact Statement}
\wfsis{} estimates matrix permanents without bias and consistently estimates posterior matching probabilities by self-normalized importance sampling. More accurate posterior calibration may aid scientific workflows such as biological atlas registration and multi-object data association, though calibration remains conditional on the user's generative model and does not mitigate model misspecification. We foresee no specific adverse societal risks beyond those common to general probabilistic inference methods.

\bibliography{references}
\bibliographystyle{icml2027}

\newpage
\appendix
\onecolumn
\section{Proofs and Supporting Results}
\label{app:proofs}

\subsection{Proof of \texorpdfstring{\Cref{prop:unbiased}}{Proposition 3.1}}
\begin{proof}
We establish exactness in two stages.

\emph{Stage 1 (Root Dulmage--Mendelsohn decomposition and degree-2 contractions).}
By the Dulmage--Mendelsohn theorem \citep{dulmage1958coverings}, an edge $e \in E(W)$ participates in at least one perfect matching in $\calM(W)$ if and only if $e$ lies inside one of the strongly connected components $B^{(1)}, \dots, B^{(C)}$ of the directed residual graph induced by any maximum matching. Thus $\calM(W) \cong \prod_{c=1}^C \calM(B^{(c)})$ and $w(M) = \prod_{c=1}^C w_c(M_c)$ with zero loss of support.
For a degree-2 row $i$ with positive weights $w_1 = W_{i,c_1} > 0$ and $w_2 = W_{i,c_2} > 0$, every $M \in \calM(W)$ matches $i$ to $c_1$ or $c_2$ and matches the remaining column to a unique row $k \neq i$. Defining $\rho_s := w_s W_{k,c_{3-s}}$ for $s \in \{1, 2\}$, merging $(c_1, c_2)$ into super-column $c^*$ with contracted weights
\[
  \widetilde{W}_{k,c^*} = \frac{w_1}{w_1+w_2} W_{k,c_2} + \frac{w_2}{w_1+w_2} W_{k,c_1}
\]
defines a bijection between $\calM(W)$ and admissible pairs $(\widetilde{M}, s)$ with $\rho_s > 0$, where $\widetilde{M} \in \calM(\widetilde{W})$ assigns $k \to c^*$ and $s \in \{1, 2\}$ selects $(i{\to}c_1, k{\to}c_2)$ vs.\ $(i{\to}c_2, k{\to}c_1)$. The conditional expansion draws $s$ with probability $q_{\mathrm{lift}}(s \mid k) = \rho_s / (\rho_1 + \rho_2)$. For every admissible branch ($\rho_s > 0$),
\[
  \frac{w(M)}{Q(M)} = \frac{\rho_s\, w(M_{\setminus\{i,k\}})}{\widetilde{Q}(\widetilde{M})\, q_{\mathrm{lift}}(s \mid k)} = (w_1 + w_2)\frac{\widetilde{w}(\widetilde{M})}{\widetilde{Q}(\widetilde{M})},
\]
so every root contraction preserves exact support, contributes zero conditional variance, and maintains exact path-density accounting.

\emph{Stage 2 (Canonical trajectory uniqueness and unbiasedness on active blocks).}
Fix any valid matching $M \in \calM(B)$ on an active core $B$. By induction on step $t$, $H_0 = \emptyset$ is deterministic, and given prefix $H_{t-1}(M)$ consisting solely of edges in $M$, the induced subgraph $G_{t-1}$, witness matching, DM pruning decisions, message buffers $(a^{(t-1)}, b^{(t-1)})$, lowest-index minimum-degree pivot $v_t$, and proposal vector $q_t(\cdot \mid H_{t-1}(M))$ are deterministic functions of $H_{t-1}(M)$. Because $M$ is a perfect matching of $B$, DM pruning never removes an edge of $M$; hence the unique edge $e_t(M) = (v_t, u_t(M)) \in M$ remains active in $N_t(v_t)$. Since $\varepsilon > 0$ and $B_{e_t(M)} > 0$, \eqref{eq:defensive} guarantees $q_t(u_t(M) \mid H_{t-1}(M)) > 0$ regardless of whether cavity BP converged, oscillated, clipped, or hit the work cap $B_t$. Once $m_t \le K$, the exact subset-DP tail assigns positive probability $w_{\mathrm{tail}}(M_{\mathrm{tail}})/Z_{\mathrm{tail}}$. Partitioning the trajectory space as $\mathcal{T} = \{\tau(M) : M \in \calM(W)\} \sqcup \mathcal{T}_{\mathrm{fail}}$ yields
\[
  \E_{\tau \sim Q}[\omega(\tau)] = \sum_{M \in \calM(W)} Q(M)\frac{w(M)}{Q(M)} + \sum_{\tau \in \mathcal{T}_{\mathrm{fail}}} Q(\tau)\cdot 0 = \sum_{M \in \calM(W)} w(M) = \per(W).
\]
Because the weight on valid matchings is $w(M)/Q(M)$ and $0$ on dead ends, self-normalized importance sampling targets $P(M) = w(M)/\per(W)$ exactly, and forcing the deterministic transition sequence along $M$ reproduces $\log Q(M)$ identically.
\end{proof}

\subsection{Computational Cost of Message Repair}
\begin{proposition}[A Bound on the Number of Message Updates]
\label{prop:app-work}
At any active step $t$ with maximum surviving degree $\Delta_t$ and work cap $B_t$, wavefront message repair executes at most $B_t + \Delta_t - 1$ directed edge relaxations, each requiring $O(1)$ arithmetic and $0$, $2$, or $3$ hardware square roots for $f_e$ (plus one square root for damped updates on $\gamma_e < 1$ edges), independently of whether BP converges (excluding incremental DM pruning when triggered).
\end{proposition}
\begin{proof}
The wavefront queue halts once the queue empties or the relaxed-edge counter reaches $B_t$. Before the final iteration, at most $B_t - 1$ directed edge relaxations have occurred; popping one final vertex $v$ relaxes at most $\deg_t(v) \le \Delta_t$ incident directed edges, yielding at most $B_t + \Delta_t - 1$ relaxations unconditionally.
\end{proof}

\begin{remark}[Scaling Equivariance and Locality]
The fixed-point map \eqref{eq:fp} is equivariant under global reciprocal scaling $(a_e, b_e) \mapsto (c a_e, c^{-1} b_e)$ (leaving edge products $a_e b_e$, $t_e$, $f_e$, and all pivot proposal distributions invariant), while localized perturbations on arbitrary loopy graphs are not guaranteed to satisfy uniform one-step contraction. Consequently, we make no contraction claim and instead verify actual finite-budget locality directly on large active cores in \Cref{tab:app-locality}.
\end{remark}

\subsection{Bounding Relative Variance via Conditional Divergences}
\begin{proposition}[A Relative Variance Bound in Terms of $\chi^2$ Divergence]
\label{prop:app-chi2}
Let $p_t^\star := p_t^\star(\cdot \mid H_{t-1})$ denote the exact conditional at pivot $v_t$, $q_t := q_t(\cdot \mid H_{t-1})$, and $L_{\max} \le n - K$ the deterministic upper bound on sequential steps. The SIS relative variance satisfies
\[
  \log\!\big(1+\mathrm{CV}_Q^2(\omega)\big) \le \sum_{t=1}^{L_{\max}} \sup_{H_{t-1}} \chi^2(p_t^\star \parallel q_t).
\]
\end{proposition}
\begin{proof}
Observe that $1 + \mathrm{CV}_Q^2(\omega) = \E_Q[\omega^2]/Z^2 = \sum_{M \in \calM(W)} Q(M)\frac{P(M)^2}{Q(M)^2} = \E_{M \sim P}[P(M)/Q(M)]$. Because exact DP tails and root-contraction lifts share identical conditional probabilities under $P$ and $Q$, those factors cancel in $P(M)/Q(M) = \prod_{t=1}^{L(M)} p_t^\star(u_t \mid H_{t-1}) / q_t(u_t \mid H_{t-1})$. Here $L(M)$ denotes the number of sequential proposal steps for matching $M$. For $L(M) < L_{\max}$, we append deterministic steps of probability one under both laws, which leave the likelihood ratio unchanged and contribute zero conditional $\chi^2$ divergence. Define backward value functions $V_{L_{\max}}(H_{L_{\max}}) \equiv 1$ and
\[
  V_{t-1}(H_{t-1}) := \E_{u_t \sim p_t^\star(\cdot \mid H_{t-1})}\!\left[\frac{p_t^\star(u_t \mid H_{t-1})}{q_t(u_t \mid H_{t-1})}\,V_t(H_{t-1}, u_t)\right].
\]
Since $\sum_{u \in \operatorname{supp}(p_t^\star)} \frac{p_t^\star(u)^2}{q_t(u)} = 1 + \chi^2(p_t^\star \parallel q_t)$ (automatically accounting for dead-end mass $1 - \sum_{u \in \operatorname{supp}(p_t^\star)} q_t(u) \ge 0$), backward induction yields $V_{t-1}(H_{t-1}) \le \big(1 + \sup_{H_{t-1}}\chi^2(p_t^\star \parallel q_t)\big)\sup_{H_t} V_t(H_t)$, hence $1 + \mathrm{CV}_Q^2(\omega) = V_0 \le \prod_{t=1}^{L_{\max}} (1 + \sup_{H_{t-1}}\chi^2(p_t^\star \parallel q_t))$. Taking logarithms and applying $\log(1+x) \le x$ completes the proof.
\end{proof}

\subsection{Exact Calibration on Even Cycles}
\label{app:evencycle}
On an isolated positive-weight even cycle $C_{2m}$ ($m \ge 2$) with alternating matching products $U, V > 0$, every $\beta \in \calP(C_{2m})$ is parameterized by a single scalar $p \in [0, 1]$ with $\beta_e = p$ on $M_1$ ($|M_1|=m$) and $\beta_e = 1-p$ on $M_2$ ($|M_2|=m$). Substituting into $F_\gamma$ yields
\[
  F_\gamma(p) = m(1-\gamma)\big[p\log p + (1-p)\log(1-p)\big] - p\log U - (1-p)\log V.
\]
For $\gamma \in [0, 1)$, $m(1-\gamma) > 0$, so $F_\gamma$ is strictly convex on $(0, 1)$ with unique minimizer satisfying $m(1-\gamma)\log\frac{p_\gamma^\star}{1-p_\gamma^\star} = \log\frac{U}{V}$ \citep{chertkov2013approximating}. Exact marginals and $-F_\gamma(p^\star) = \log(U+V)$ hold for arbitrary $U, V > 0$ iff $m(1-\gamma) = 1$, i.e., $\gamma_{\mathrm{exact}}(C_{2m}) = 1 - 1/m$. Since $\sum_e \beta_e = m$ is constant on $\calP(C_{2m})$, $F_\gamma^{\mathrm{Breg}}(\beta) = F_\gamma(\beta) - \gamma m$ shares the identical minimizer.

\subsection{Proof of \texorpdfstring{\Cref{thm:bregman}}{Theorem 3.2}}
\begin{proof}
\emph{Part (a): Global convexity, tight heterogeneous curvature, and counterexample to the naive factor-2 bound.}
Because $F_{\bgamma}^{\mathrm{Breg}}(\beta) = F_{\bgamma}(\beta) - \sum_{e\in E}\gamma_e\beta_e$ differs from $F_{\bgamma}$ only by a linear function, its diagonal Hessian is
\[
  \frac{\partial^2 F_{\bgamma}^{\mathrm{Breg}}(\beta)}{\partial \beta_e^2}
  = \frac{1}{\beta_e} - \frac{\gamma_e}{1-\beta_e}
  = \left(\frac{1}{\beta_e} - \frac{1}{1-\beta_e}\right) + \frac{1-\gamma_e}{1-\beta_e}.
\]
Recognizing $\nabla^2 F_{\mathbf{1}}(\beta) = \operatorname{diag}(\beta_e^{-1} - (1-\beta_e)^{-1})$, we obtain
\[
  \delta^\top \nabla^2 F_{\bgamma}^{\mathrm{Breg}}(\beta)\,\delta
  = \frac{1}{2}\sum_{v \in U \cup V}\!\left[\sum_{e \ni v}\frac{\delta_e^2}{\beta_e} - \sum_{e \ni v}\frac{\delta_e^2}{1-\beta_e}\right]
  + \sum_{e \in E}\frac{(1-\gamma_e)\,\delta_e^2}{1-\beta_e}.
\]
We verify nonnegativity of each vertex bracket for any $x \in \operatorname{int}(\Delta_d)$ ($\sum_{k=1}^d x_k = 1$, ordered $x_1 = \max_k x_k$) and $\sum_{k=1}^d \delta_k = 0$:
\begin{itemize}
  \item If $x_1 \le 1/2$, then $x_k \le 1-x_k$ for all $k$, so $\sum_k \delta_k^2/x_k \ge \sum_k \delta_k^2/(1-x_k)$ term by term.
  \item If $x_1 > 1/2$, then $x_k < 1/2$ and $c_k := \frac{1}{x_k} - \frac{1}{1-x_k} = \frac{1-2x_k}{x_k(1-x_k)} > 0$ for all $k \ge 2$. By Cauchy--Schwarz on $-\delta_1 = \sum_{k=2}^d \delta_k$, $\sum_{k=2}^d c_k \delta_k^2 \ge \delta_1^2 / \sum_{k=2}^d g(x_k)$, where $g(t) := \frac{t(1-t)}{1-2t}$ satisfies $g(0)=0$ and $g''(t) = \frac{2}{(1-2t)^3} > 0$ on $[0, 1/2)$. Hence $g$ is superadditive: $\sum_{k=2}^d g(x_k) \le g(\sum_{k=2}^d x_k) = g(1-x_1) = (\frac{1}{1-x_1}-\frac{1}{x_1})^{-1}$, yielding $\sum_{k=1}^d \delta_k^2/x_k \ge \sum_{k=1}^d \delta_k^2/(1-x_k)$.
\end{itemize}
Dropping the nonnegative vertex sum gives $\delta^\top \nabla^2 F_{\bgamma}^{\mathrm{Breg}}(\beta)\,\delta \ge \sum_{e\in E}\frac{(1-\gamma_e)\delta_e^2}{1-\beta_e} \ge \sum_{e\in E}(1-\gamma_e)\delta_e^2$.

To confirm tightness and disprove the naive heterogeneous factor-2 bound $\sum_e 2(1-\gamma_e)\delta_e^2$, take $C_4$ with $\beta = (p, 1{-}p, 1{-}p, p)$, $\bgamma = (1, \frac{1}{2}, \frac{1}{2}, 1)$, and $\delta = (+1, -1, -1, +1) \in T\calP(C_4)$. Direct evaluation gives
\[
  \delta^\top \nabla^2 F_{\bgamma}^{\mathrm{Breg}}(\beta)\,\delta = 2\left(\frac{1}{p} - \frac{1}{1-p}\right) + 2\left(\frac{1}{1-p} - \frac{1/2}{p}\right) = \frac{1}{p},
\]
matching $\sum_e \frac{(1-\gamma_e)\delta_e^2}{1-\beta_e} = \frac{1/2}{p} + \frac{1/2}{p} = \frac{1}{p}$ with exact equality for every $p \in (0, 1)$, whereas the naive factor-2 bound evaluates to $2(\frac{1}{2}+\frac{1}{2}) = 2 > 1/p$ for every $p > 1/2$ (e.g., $1.667 < 2$ at $p{=}0.6$ and $1.053 < 2$ at $p{=}0.95$).
When $\gamma_e \equiv \gamma$ is homogeneous, factoring $(1-\gamma)$ out at each vertex gives $\sum_{k=1}^d \delta_k^2/x_k \ge \big(\sum_{k=1}^d |\delta_k|\big)^2$ by Cauchy--Schwarz since $\sum_k x_k = 1$; because $\sum_k \delta_k = 0$, the positive and negative parts share equal sum $A := \sum_{\delta_k \ge 0}\delta_k = \sum_{\delta_k < 0}(-\delta_k)$, so $\big(\sum_k |\delta_k|\big)^2 = 4A^2 = 2A^2 + 2A^2 \ge 2\big(\sum_{\delta_k \ge 0}\delta_k^2 + \sum_{\delta_k < 0}\delta_k^2\big) = 2\|\delta\|_2^2$, recovering $\delta^\top \nabla^2 F_\gamma^{\mathrm{Breg}}(\beta)\,\delta \ge 2(1-\gamma)\|\delta\|_2^2$.

\emph{Part (b): Objective change and first-order offset elimination.}
Differentiating $\KL(1-x \parallel 1) = (1-x)\log(1-x) + x$ gives $-\log(1-x)$, so $\partial_{\beta_e} F_{\bgamma}^{\mathrm{Breg}}(\beta) = \log(\beta_e/B_e) + 1 + \gamma_e\log(1-\beta_e)$. In contrast, uncentered $\partial_{\beta_e} F_{\bgamma}(\beta) = \log(\beta_e/(e^{-\gamma_e}B_e)) + 1 + \gamma_e\log(1-\beta_e)$ injects an edge-dependent constant $+\gamma_e$ that cannot be absorbed by vertex Lagrange multipliers whenever $\gamma_{ij}$ cannot be decomposed into additive row/column potentials $u_i + v_j$, shifting effective edge weights by $e^{1-\gamma_e}$ as $\beta_e \to 0$. On the asymmetric $2\times 2$ cycle of \Cref{rem:zerocurv} (whose exact permanent marginal is $4/13 \approx 0.3077$, achieved by uniform $\gamma \equiv 1/2$), the heterogeneous stationarity equations solve analytically to $\beta_{11} = 4/(9e) \approx 0.1635$ for $F_{\bgamma}$ versus $\beta_{11} = 4/9 \approx 0.4444$ for $F_{\bgamma}^{\mathrm{Breg}}$, directly isolating the artificial $1/e$ linear-offset factor removed by Bregman centering.

\emph{Part (c): Exact KKT correspondence with constant-free fixed points.}
By convexity (Part~(a)), $\beta \in \operatorname{int}(\calP(B))$ minimizes $F_{\bgamma}^{\mathrm{Breg}}$ iff there exist positive multipliers $(R_i, C_j)$ such that $\beta_{ij}(1-\beta_{ij})^{\gamma_{ij}} = B_{ij}/(R_i C_j)$ for all $(i,j) \in E$.
($\Rightarrow$) Given any positive fixed point $(a, b)$ of \eqref{eq:fp} with $t_e = 1 + B_e a_e b_e$, $f_e = t_e^{-(1-\gamma_e)/2}$, and $\beta_e = B_e a_e b_e / t_e$ (so $1 - \beta_e = t_e^{-1}$), define $R_i := \sum_{k} B_{ik} b_{ik} f_{ik}$ and $C_j := \sum_{\ell} B_{\ell j} a_{\ell j} f_{\ell j}$. Adding the excluded edge $(i,j)$ back to \eqref{eq:fp} yields $R_i = B_{ij} b_{ij} f_{ij} + f_{ij}/a_{ij} = f_{ij} t_{ij}/a_{ij}$, hence $B_{ij} b_{ij} f_{ij}/R_i = B_{ij} a_{ij} b_{ij}/t_{ij} = \beta_{ij}$, so $\sum_j \beta_{ij} = 1$ (and symmetrically $\sum_i \beta_{ij} = 1$ with $C_j = f_{ij} t_{ij}/b_{ij}$). Multiplying $R_i$ and $C_j$ gives
\[
  R_i C_j = \frac{f_{ij}^2 t_{ij}^2}{a_{ij} b_{ij}} = \frac{t_{ij}^{1+\gamma_{ij}}}{a_{ij} b_{ij}}
  \implies \frac{B_{ij}}{R_i C_j} = \frac{B_{ij} a_{ij} b_{ij}}{t_{ij}^{1+\gamma_{ij}}} = \beta_{ij}(1-\beta_{ij})^{\gamma_{ij}}.
\]
($\Leftarrow$) Conversely, given any interior KKT minimizer $\beta$ with multipliers $(R_i, C_j)$, set $f_e := (1-\beta_e)^{(1-\gamma_e)/2}$, $a_e := f_e / (R_i(1-\beta_e))$, and $b_e := f_e / (C_j(1-\beta_e))$. Then $B_e a_e b_e = \frac{B_e}{R_i C_j}\frac{f_e^2}{(1-\beta_e)^2} = \frac{\beta_e}{1-\beta_e}$, so $t_e = (1-\beta_e)^{-1}$ and $t_e^{-(1-\gamma_e)/2} = f_e$ is self-consistent. Moreover $B_{ik} b_{ik} f_{ik} = R_i \beta_{ik}$, so summing over $k \neq j$ gives $\sum_{k \neq j} B_{ik} b_{ik} f_{ik} = R_i(1-\beta_{ij}) = f_{ij}/a_{ij}$, recovering \eqref{eq:fp}.
\end{proof}

\begin{remark}[Concrete Offset Removal on a $2\times 2$ Cycle]
\label{rem:zerocurv}
On $B = \bigl(\begin{smallmatrix}0.4 & 0.6\\ 0.6 & 0.4\end{smallmatrix}\bigr)$, the exact permanent marginal is $\beta_{11}^{\mathrm{exact}} = 4/13 \approx 0.308$ (matched by uniform $\gamma{\equiv}1/2$). Under $\bgamma = \bigl(\begin{smallmatrix}1 & 1/2\\ 1/2 & 1\end{smallmatrix}\bigr)$, uncentered $F_{\bgamma}$ incurs an artificial $1/e$ offset ($\beta_{11} = 4/(9e) \approx 0.164$, needing $e^{(1-\gamma_e)/2}$), whereas $F_{\bgamma}^{\mathrm{Breg}}$ removes this $1/e$ factor, giving $\beta_{11} = 4/9 \approx 0.444$ via \eqref{eq:fp}.
\end{remark}

\section{Experimental Details and Additional Results}
\label{app:benchmarks}

\subsection{Implementation and Experimental Setup}
\label{app:protocol}
\Cref{tab:app-repro} summarizes the hardware, compilation, per-suite sample budgets $(S, R)$, synthetic data generators, and code base used across all experiments; algorithmic numerics follow below, and \Cref{alg:wf-repair} details the local message-repair subroutine invoked in \Cref{alg:wfsis} (Lines~13--14).

\begin{table}[!htbp]
\centering
\caption{\textbf{Experimental settings and implementation details.} Summary across all benchmarks and audits.}
\label{tab:app-repro}
\footnotesize
\setlength{\tabcolsep}{4.0pt}
\begin{tabular}{@{}l>{\raggedright\arraybackslash}p{12.6cm}@{}}
\toprule
Dimension & Specification \\
\midrule
Hardware \& Pinning & Intel Core i7-13700K; single-threaded on dedicated physical cores with per-round randomized arm interleaving. \\
Toolchains & Zig/Clang C++17 (\texttt{-O3}) for all native engines (including official AWF and DeepNIS); Numba JIT for the 30-matrix same-backend isolation (\Cref{tab:app-numba}). \\
Budgets $(S, R)$ & Main~89 ($S{\in}\{48\text{--}512\}, R{\in}\{6\text{--}10\}$); Held-Out~32 \& External AWF~57 ($S{\in}\{48\text{--}192\}, R{=}16$); DeepNIS 16-matrix boundary ($S{\in}\{128,256\}, R{=}12$); Biological NeuroPAL/WormND ($n{\in}\{14,20,28,40\}$, SIS $S{\in}\{1{,}024,1{,}536\}$, Zanella-TI 17/33 rungs). Per-experiment budgets and schedules are detailed in each table caption and the code repository. \\
Synthetic Generators & 5-family suite ($n{\in}\{60,120,240\}$): 3-core unit ($+0.8/n$ edges), 3-core lognormal ($+1.2/n$, $\exp\mathcal{N}(0,2.5^2)$), weighted dense 3-core ($\exp\mathcal{U}[-10,10]$), 2D RBF ($\sigma{=}0.65/\sqrt{n}$), and near-diagonal stiff ($\exp\mathcal{U}[-2,0.5]$ off-diag, $\exp\mathcal{U}[2.5,4]$ diag). High-Girth: irreducible $d$-regular ($d{\in}\{3,4,8\}, n{\le}1000$, unit or $\exp\mathcal{N}(0,\sigma^2)$, $\sigma{\in}\{1.5,2.0\}$). Exact-Truth: bandwidth-2 bands ($n{\le}1000$) and 2D grids ($16^2$--$32^2$, unit or $\exp\mathcal{N}(0,\sigma^2)$, $\sigma{\in}\{0.8,1.0,1.5\}$). \\
Code Availability & Code will be released upon peer-reviewed publication (cutpoints $0.25/0.75$ fixed before held-out). \\
\bottomrule
\end{tabular}
\end{table}

\begin{itemize}
  \item \textbf{BP, Sinkhorn, and Wavefront Numerics:} Root balancing runs Sinkhorn scaling to residual tolerance $10^{-6}$ (up to $400$ iterations), and root cavity BP iterates \eqref{eq:fp} with $1/2$ log-domain message damping to residual tolerance $10^{-5}$ or the sweep cap ($600$ sweeps on pure-$\gamma{=}1$ blocks; $800$ sweeps on blocks with $\gamma_e < 1$). For $\gamma_e \in \{1, 3/4, 1/2\}$, $(1-\gamma_e)/2 \in \{0, 1/8, 1/4\}$ evaluates $f_e(t_e)$ via $0$, $3$, or $2$ hardware square roots without inner \texttt{exp}/\texttt{log} calls. Along each trajectory, incremental DM pruning runs when triggered, cavity messages are clamped to $[e^{-35}, e^{35}]$, and reweighted edges ($\gamma_e < 1$) use $1/2$ log-domain numerical message damping ($m^{\mathrm{new}} \leftarrow \sqrt{m^{\mathrm{old}}\,m^{\mathrm{raw}}}$) whereas $\gamma_e{=}1$ edges use undamped clipped updates, stopping once relative updates fall below $\tau{=}0.05$ or relaxed edges hit $B_t = \max(32, 4|E_t|)$ (decoupled in \Cref{tab:app-decouple}).
  \item \textbf{Thermodynamic Integration (Zanella-TI):} Evaluates $J \in \{17, 33\}$ inverse-temperature rungs on the cubic schedule $\beta_j = (j/(J{-}1))^3$ ($j = 0, \dots, J{-}1$) via trapezoidal integration, using $614{,}400$ transitions per setting for the $50\times$ audits at $n \in \{14, 20\}$ (versus $12{,}288$ at $1\times$) and $184{,}320$ transitions ($33$ rungs) at $n \in \{28, 40\}$.
  \item \textbf{Timing and Resampling Units:} Initialization time $t_{\mathrm{init}}$ (covering root DM decomposition, degree-1/2 contraction, Sinkhorn balancing, $G_4$ cycle scoring, and root BP) is included in all $t_{1\%}$ costs. Unless noted otherwise, 95\% CIs in Tables~\ref{tab:main} and \ref{tab:internal-89} use 5{,}000 matrix-level bootstrap resamples; \Cref{tab:app-cluster-ci} confirms every significance conclusion under cluster bootstrap grouping binary/weighted twins sharing a SuiteSparse base matrix or sparsity support. Exact SuiteSparse and synthetic matrix identifiers corresponding to main-text labels appear in the respective appendix tables and code repository.
\end{itemize}

\begin{algorithm}[!htbp]
\caption{Local Message Repair}
\label{alg:wf-repair}
\begin{algorithmic}[1]
  \STATE {\bfseries Input:} Committed edge $(r_t, c_t)$, pivot degree $d_t$, chosen probability $q_t(u_t)$, active CSR/CSC subgraph $G_t$, witness matching, messages $(a, b)$, edge parameters $\gamma_e$, shift tolerance $\tau{=}0.05$, work cap $B_t{=}\max(32, 4|E_t|)$.
  \STATE Delete $r_t$, $c_t$, and all incident edges in compact CSR/CSC; collect surviving boundary rows $S_r$ and columns $S_c$ (if any $v \in S_r \cup S_c$ has $\deg_t(v){=}0$, abort with $\omega_s \leftarrow 0$).
  \IF{$d_t \ge 2$ {\bfseries and} $q_t(u_t) < 0.33$}
    \STATE Repair witness matching via BFS augmenting paths (abort if none); compute Tarjan SCCs on the directed residual graph, delete cross-SCC edges, and record their endpoints in $P_r, P_c$.
  \ENDIF
  \STATE Advance deduplication stamp $s_q$; initialize FIFO queue $\mathcal{Q}$ with every active $v \in S_r \cup P_r \cup S_c \cup P_c$ having $\deg_t(v) \ge 2$ and $\texttt{in\_q}[v] \neq s_q$, setting $\texttt{in\_q}[v] \leftarrow s_q$; set $\texttt{relaxed} \leftarrow 0$.
  \WHILE{$\mathcal{Q}$ is nonempty {\bfseries and} $\texttt{relaxed} < B_t$}
    \STATE Pop $v$ from $\mathcal{Q}$ and clear $\texttt{in\_q}[v] \leftarrow 0$; if $v$ is inactive or $\deg_t(v) < 2$, continue; $\texttt{relaxed} \leftarrow \texttt{relaxed} + \deg_t(v)$.
    \STATE For every active incident edge $e=(v, w)$ (row $v$ shown; column $v$ symmetric), evaluate $f_e = (1 + B_e a_e b_e)^{-(1-\gamma_e)/2}$, cavity terms $T_e = B_e b_e f_e$, and leave-one-out sums $D_e = \sum_{e' \ni v,\, e' \neq e} T_{e'}$.
    \FOR{each active edge $e=(v, w)$ incident to $v$}
      \STATE Update $a_e^{\mathrm{new}} \leftarrow \operatorname{clip}(1/D_e, e^{-35}, e^{35})$ if $\gamma_e{=}1$, else $\operatorname{clip}(\sqrt{a_e^{\mathrm{old}} f_e / D_e}, e^{-35}, e^{35})$.
      \IF{$|a_e^{\mathrm{new}} - a_e^{\mathrm{old}}| > \tau\, a_e^{\mathrm{old}}$ {\bfseries and} $w$ is active {\bfseries and} $\deg_t(w) \ge 2$ {\bfseries and} $\texttt{in\_q}[w] \neq s_q$}
        \STATE Push $w$ onto $\mathcal{Q}$ and set $\texttt{in\_q}[w] \leftarrow s_q$.
      \ENDIF
    \ENDFOR
  \ENDWHILE
\end{algorithmic}
\end{algorithm}
\FloatBarrier

\subsection{Locality and Accuracy of Message Repair}
\label{app:locality}
To empirically measure wavefront locality on large loopy graphs, we instrumented an isolated diagnostic build of \wfsis{} across four representative large cores ($32$ trajectories per graph, $2{,}784$--$15{,}584$ active steps each) and measured: (i)~the fraction of surviving active edges visited per step (vs.\ $100\%$ for even a single full-graph sweep), (ii)~the post-deletion gauge-invariant shifts $|\Delta\log(a_e b_e)|$ and $|\Delta\beta_e|$ between carried-over messages and a 600-sweep full-graph BP reference ($\text{tol}=10^{-6}$) binned by bipartite hop distance $d \in \{1, 2, 3, 4, \ge 5\}$ from the deleted/DM boundary, and (iii)~next-pivot proposal TV and $\KL(q^{\mathrm{full}} \parallel q)$ comparing local wavefront repair against stale un-repaired messages (\Cref{tab:app-locality}).
Across all four graphs, the median step touches only $1.6\%$--$10.6\%$ of active edges (mean $5.5\%$--$18.5\%$), marginal shifts $|\Delta\beta_e|$ decay by $7.6\times$ to $>10^8\times$ from $d{=}1$ to $d{\ge}5$, and wavefront repair reduces next-pivot proposal KL by $5.4\times$--$80\times$ relative to stale messages; on \texttt{662\_bus\_u}, disconnected components provide a background-drift diagnostic (median $|\Delta\log(ab)| = 0.014$, $|\Delta\beta| = 0.0022$).

\begin{table}[!htbp]
\centering
\caption{\textbf{Locality of message updates and accuracy of the resulting proposals.} Measurements across four representative large cores (\wfsis{}, $32$ trajectories/graph). Visit\%: median [IQR] (mean) fraction of active edges touched per step; Cap\%: steps hitting $B_t$. Hop-distance columns report median $|\Delta\log(a_e b_e)|$ (or mean for \texttt{Trefethen\_500\_w}, where median is $0$ due to extreme diagonal weights) and mean $|\Delta\beta_e|$ from $d{=}1$ to $d{\ge}5$. Proposal columns report next-pivot mean TV and $\KL(q^{\mathrm{full}}\parallel q)$ vs.\ 600-sweep full-graph BP (Wavefront vs.\ stale pre-repair).}
\label{tab:app-locality}
\footnotesize
\setlength{\tabcolsep}{1.8pt}
\begin{tabular}{@{}lrrrrrrrrrr@{}}
\toprule
 & Visit\% & Cap & \multicolumn{5}{c}{$|\Delta\log(a_e b_e)|$ by hop} & \multicolumn{2}{c}{Next-Pivot (WF / Stale)} \\
\cmidrule(lr){4-8}\cmidrule(lr){9-10}
Matrix ($m_{\mathrm{c}}, |E|$) & Med [IQR] (Mean) & \% & $d{=}1$ & $d{=}2$ & $d{=}3$ & $d{=}4$ & $d{\ge}5$ & TV & $\KL$ \\
\midrule
\texttt{662\_bus\_u} ($574, 2.2$k) & 3.1 [1.5, 6.7] (5.5) & 0.5 & 0.337 & 0.105 & 0.055 & 0.039 & 0.005$^\dagger$ & 0.030/0.084 & 6.5e-3/3.5e-2 \\
\texttt{Trefethen\_500\_w} ($500, 8.5$k) & 6.4 [4.4, 14.9] (18.5) & 9.2 & 0.958$^*$ & 0.480$^*$ & 0.207$^*$ & 0.164$^*$ & 0.151$^*$ & 0.002/0.021 & 2.2e-4/1.8e-2 \\
\texttt{d3\_n500\_ln2.0} ($500, 1.5$k) & 1.6 [0.3, 12.9] (17.0) & 10.5 & 0.288 & 0.207 & 0.103 & 0.079 & 0.091 & 0.002/0.007 & 1.9e-4/1.1e-2 \\
\texttt{banded\_n100\_w} ($100, 494$) & 10.6 [6.5, 19.1] (16.1) & 1.3 & 0.182 & 0.068 & 0.040 & 0.024 & 0.011 & 0.007/0.057 & 3.5e-4/2.5e-2 \\
\bottomrule
\end{tabular}
\par\vspace{2pt}
\raggedright\footnotesize Mean $|\Delta\beta_e|$ from $d{=}1$ to $d{\ge}5$: \texttt{662\_bus\_u} drops from $9.6{\times}10^{-2}$ to $5.3{\times}10^{-3}$; \texttt{Trefethen\_500\_w} from $4.8{\times}10^{-4}$ to $5.1{\times}10^{-13}$ ($^*$means shown for $|\Delta\log(ab)|$); \texttt{d3\_n500\_ln2.0} from $3.2{\times}10^{-2}$ to $4.2{\times}10^{-3}$; \texttt{banded\_n100\_w} from $5.6{\times}10^{-2}$ to $1.9{\times}10^{-3}$. $^\dagger$Disconnected SCCs on \texttt{662\_bus\_u} have median $|\Delta\log(ab)|{=}0.014$ (background-drift diagnostic).
\end{table}

\subsection{Cost Projections and Bootstrap Sensitivity}
\label{app:rmse-cluster}
\Cref{tab:app-rmse-wall} supplements main-text \Cref{fig:rmse-main} across all three low-ESS exact-truth weighted graphs ($S \in \{128, 512, 2048\}$, $R{=}24$ interleaved replicates), contrasting empirical relative RMSE $\sqrt{R^{-1}\sum_{r=1}^R (\hat{Z}_r/Z - 1)^2}$ against cross-batch $t_{1\%}^{\mathrm{batch}}$ and the exact-truth-RMSE-based projected cost $t_{1\%}^{\mathrm{RMSE}} = \bar{t}_{\mathrm{init}} + \max(1, (\mathrm{RMSE}/0.01)^2)\bar{t}_{\mathrm{batch}}$.
For \wfsis{} and \wfgthree{} on both weighted bands (\texttt{ln1.0} and \texttt{ln1.5}), actual RMSE follows clean $S^{-1/2}$ decay and $t_{1\%}^{\mathrm{batch}}$ agrees with $t_{1\%}^{\mathrm{RMSE}}$ within $1\%$--$10\%$ ($\rho{=}1.000$ across all five methods).
On \texttt{grid\_16x16\_w\_ln1.0}, \wfgthree{} converges steadily down to $0.158$ RMSE, whereas \wfsis{} ($12.8\%$ reweighted) suffers a heavy-tail upward spike at $S{=}2048$ (RMSE $1.369$) and the remaining three arms stay downwardly biased across all 24 replicates ($\rho{=}0.900$).
\Cref{tab:app-cluster-ci} confirms that cluster bootstrap preserves every significance conclusion in \Cref{tab:main,tab:internal-89}.

\begin{table}[!htbp]
\centering
\caption{\textbf{Relative RMSE and runtime at different sampling budgets.} Empirical relative RMSE vs.\ actual end-to-end wall-clock time across three draw budgets ($R{=}24$ interleaved replicates) on three low-ESS exact-truth weighted graphs (supplementing main-text \Cref{fig:rmse-main} with \texttt{banded\_n100\_ln1.5}), contrasted against cross-batch projected $t_{1\%}^{\mathrm{batch}}$ and exact-truth-RMSE-based projected cost $t_{1\%}^{\mathrm{RMSE}} = \bar{t}_{\mathrm{init}} + \max(1, (\mathrm{RMSE}/0.01)^2)\bar{t}_{\mathrm{batch}}$ at $S{=}2048$.}
\label{tab:app-rmse-wall}
\footnotesize
\setlength{\tabcolsep}{2.6pt}
\begin{tabular}{@{}llrrrrrrrr@{}}
\toprule
 & & \multicolumn{2}{c}{$S{=}128$} & \multicolumn{2}{c}{$S{=}512$} & \multicolumn{4}{c}{$S{=}2048$} \\
\cmidrule(lr){3-4}\cmidrule(lr){5-6}\cmidrule(lr){7-10}
Graph ($\rho_{t_{1\%}}$) & Method & ms & RMSE & ms & RMSE & ms & RMSE [95\% CI] & $t_{1\%}^{\mathrm{batch}}$ (s) & $t_{1\%}^{\mathrm{RMSE}}$ (s) \\
\midrule
\texttt{banded\_n100\_ln1.0} & \wfsis{} & 34.9 & 0.353 & 114 & 0.158 & 421 & 0.083 [0.040, 0.118] & 28.8 & 28.3 \\
($\rho = 1.000$) & \wfgone{} & 29.7 & 3.281 & 99.4 & 1.517 & 367 & 0.281 [0.219, 0.338] & 231 & 285 \\
 & \wfgthree{} & 36.1 & \textbf{0.072} & 109 & \textbf{0.052} & 388 & \textbf{0.023} [0.014, 0.030] & \textbf{2.01} & \textbf{1.94} \\
 & Local Sinkhorn & 13.1 & 0.641 & 37.9 & 0.501 & 125 & 0.509 [0.370, 0.686] & 435 & 313 \\
 & AWF (official) & 19.8 & 1.214 & 73.7 & 1.032 & 290 & 1.673 [0.333, 2.829] & 4{,}972 & 8{,}068 \\
\midrule
\texttt{banded\_n100\_ln1.5} & \wfsis{} & 35.2 & 0.941 & 116 & 0.258 & 435 & 0.101 [0.073, 0.127] & 43.9 & 43.5 \\
($\rho = 1.000$) & \wfgone{} & 31.5 & 4.993 & 106 & 0.420 & 398 & 0.612 [0.270, 0.977] & 1{,}567 & 1{,}469 \\
 & \wfgthree{} & 38.4 & \textbf{0.102} & 119 & \textbf{0.054} & 429 & \textbf{0.023} [0.018, 0.027] & \textbf{2.21} & \textbf{2.12} \\
 & Local Sinkhorn & 13.1 & 1.636 & 37.2 & 0.728 & 125 & 1.012 [0.387, 1.614] & 1{,}211 & 1{,}236 \\
 & AWF (official) & 20.6 & 0.773 & 77.0 & 0.754 & 302 & 0.702 [0.334, 1.099] & 1{,}856 & 1{,}479 \\
\midrule
\texttt{grid\_16x16\_w\_ln1.0} & \wfsis{} & 65.4 & 0.543 & 241 & 0.398 & 920 & 1.369 [0.349, 2.214]$^\dagger$ & 12{,}722 & 17{,}113 \\
($\rho = 0.900$) & \wfgone{} & 62.0 & 0.704 & 232 & 0.649 & 894 & 0.596 [0.527, 0.654]$^*$ & 2{,}020 & 3{,}155 \\
 & \wfgthree{} & 52.1 & \textbf{0.361} & 178 & \textbf{0.235} & 678 & \textbf{0.158} [0.110, 0.202] & \textbf{152} & \textbf{167} \\
 & Local Sinkhorn & 15.4 & 2.769 & 48.3 & 0.830 & 173 & 0.741 [0.581, 0.928]$^*$ & 1{,}994 & 924 \\
 & AWF (official) & 25.9 & 1.618 & 97.4 & 6.012 & 385 & 0.684 [0.602, 0.754]$^*$ & 3{,}496 & 1{,}790 \\
\bottomrule
\end{tabular}
\par\vspace{2pt}
\raggedright\footnotesize $^\dagger$Single heavy-tail upward replicate at $S{=}2048$ (mean bias $+0.175$). $^*$All 24 replicates remain downwardly biased at $S{=}2048$ (mean bias $-0.442$ to $-0.560$), illustrating finite-sample heavy-tail underestimation on homogeneous weighted grids.
\end{table}

\begin{table}[!htbp]
\centering
\caption{\textbf{Sensitivity of confidence intervals to the bootstrap resampling unit.} Matrix-level 95\% CIs vs.\ cluster bootstrap (5{,}000 resamples) grouping binary/weighted twins sharing a SuiteSparse base matrix name (and strict sparsity-support clustering on Main~89). All significance conclusions are preserved.}
\label{tab:app-cluster-ci}
\footnotesize
\setlength{\tabcolsep}{3.5pt}
\begin{tabular}{@{}llccccc@{}}
\toprule
Table / Metric & Comparison & $N$ & Clusters $C$ & Gmean & Matrix 95\% CI & Cluster 95\% CI \\
\midrule
\Cref{tab:main} ($t_{1\%}^{\mathrm{batch}}$) & SuiteSparse Active: AWF / WF & 25 & 21 & 3.85$\times$ & [1.91, 8.93] & [1.69, 9.13] \\
 & SuiteSparse Active: Local Sinkh.\ / WF & 25 & 21 & 2.16$\times$ & [1.18, 4.49] & [1.14, 4.26] \\
 & SuiteSparse All: AWF / WF & 31 & 26 & 8.31$\times$ & [3.44, 22.9] & [3.12, 22.4] \\
 & Held-Out Mixed: AWF / WF & 32 & 30 & 11.2$\times$ & [4.66, 26.9] & [4.76, 25.3] \\
 & Held-Out Mixed: Local Sinkh.\ / WF & 32 & 30 & 7.62$\times$ & [3.54, 16.3] & [3.59, 15.4] \\
 & Held-Out SuiteSparse: AWF / WF & 12 & 10 & 2.28$\times$ & [0.80, 6.71] & [0.66, 6.68] \\
 & Combined External Active: AWF / WF & 57 & 51 & 7.02$\times$ & [3.86, 13.0] & [3.75, 13.2] \\
\midrule
\Cref{tab:internal-89} ($t_{1\%}^{\mathrm{ESS}}$) & Main 89: \wfgone{} / WF & 89 & 84 / 77$^\dagger$ & 1.35$\times$ & [1.08, 1.75] & [1.08, 1.74] / [1.07, 1.74] \\
 & Main 89: \wfgthree{} / WF & 89 & 84 / 77$^\dagger$ & 1.64$\times$ & [1.20, 2.24] & [1.20, 2.23] / [1.17, 2.34] \\
 & Main 89: \wfhyb{} / WF & 89 & 84 / 77$^\dagger$ & 1.18$\times$ & [0.98, 1.42] & [0.98, 1.41] / [0.98, 1.42] \\
 & Main 89: Uncentered $G_4$ / WF & 89 & 84 / 77$^\dagger$ & 0.99$\times$ & [0.83, 1.17] & [0.83, 1.16] / [0.84, 1.15] \\
 & Main 89: Block Switch / WF & 89 & 84 / 77$^\dagger$ & 0.99$\times$ & [0.77, 1.28] & [0.77, 1.29] / [0.76, 1.30] \\
\bottomrule
\end{tabular}
\par\vspace{2pt}
\raggedright\footnotesize $^\dagger$First cluster count ($C{=}84$) merges the 5 SuiteSparse binary/weighted twin pairs; second ($C{=}77$) additionally groups exact-truth bands/grids sharing identical sparsity support.
\end{table}

\subsection{Separating Fractional Reweighting from Message Damping}
\label{app:decouple}
\Cref{tab:app-decouple} evaluates a $6$-arm factorial decoupling under identical update budgets ($800$-sweep root cap, $B_t = \max(32, 4|E_t|)$, $R{=}16$ interleaved replicates; varying the objective under both fixed damping masks without an undamped $G_4$-Bregman arm).
Holding the damping mask fixed, the fractional objective delivers large gains on three cyclic weighted graphs ($20.2\times$, $368\times$, $2.24\times$ under the $G_4$ mask; $29.8\times$--$167\times$ under uniform damping, plus $8.8\times$ for \wfgthree{} on \texttt{grid\_16x16\_w}) while increasing cost on \texttt{grid\_16x16\_w} under the $G_4$ mask ($478$ to $5{,}960$\,s).
Expanding numerical message damping further is topology-dependent: adding global $1/2$ damping to \wfsis{} (WF-SIS, all damp) improves the three cyclic weighted matrices by $1.37\times$--$2.84\times$ while slowing \texttt{Trefethen\_500\_u} by $8.6\times$ and \texttt{d3\_n500\_ln2.0} by $1.55\times$, whereas enabling global damping under pure $\gamma{\equiv}1$ ($\gamma{=}1$, all damp vs.\ $\gamma{=}1$, no damp) degrades those two cores by $8.9\times$ and $39.4\times$.

\begin{table}[!htbp]
\centering
\caption{\textbf{Effects of fractional reweighting and message damping.} Six-arm factorial decoupling across six representative graphs ($R{=}16$ interleaved replicates, fixed 800-sweep root cap and wavefront work cap $B_t$). Columns show pooled ESS\%, pooled $t_{1\%}^{\mathrm{ESS}}$ (s), and exact relative RMSE where available ($\log Z$ truth: $132.55$ on \texttt{banded\_n100\_w}, $102.83$ on \texttt{grid\_16x16\_w}).}
\label{tab:app-decouple}
\footnotesize
\setlength{\tabcolsep}{2.4pt}
\begin{tabular}{@{}llcccrrrrr@{}}
\toprule
Graph ($S{\times}R$) & Arm & $\gamma_e$ Obj. & WF Damp & Rewt/Damp & Root It. & ESS\% & $t_{1\%}^{\mathrm{ESS}}$ (s) & Exact RMSE & $\log\bar{Z}$ \\
\midrule
\texttt{banded\_n100\_w} & $\gamma{=}1$, no damp & $\gamma{\equiv}1$ & none & 0 / 0 & 800 & 0.70 & 255 & 0.456 & 132.12 \\
($512{\times}16$) & $\gamma{=}1$, $G_4$ damp & $\gamma{\equiv}1$ & $G_4$ only & 0 / 67 & 800 & 0.53 & 368 & 0.548 & 132.34 \\
 & $\gamma{=}1$, all damp & $\gamma{\equiv}1$ & all & 0 / 494 & 800 & 0.83 & 191 & 0.576 & 132.59 \\
 & \wfsis{} & $G_4$-Breg & $G_4$ only & 67 / 67 & 800 & 10.2 & 18.2 & 0.128 & 132.56 \\
 & WF-SIS, all damp & $G_4$-Breg & all & 67 / 494 & 800 & 21.3 & 6.40 & 0.090 & 132.52 \\
 & \wfgthree{} & $\gamma{\equiv}3/4$ & all & 494 / 494 & 800 & \textbf{45.4} & \textbf{2.25} & \textbf{0.058} & 132.56 \\
\midrule
\texttt{grid\_16x16\_w} & $\gamma{=}1$, no damp & $\gamma{\equiv}1$ & none & 0 / 0 & 473 & 0.05 & 8{,}476 & 1.979 & 102.86 \\
($512{\times}16$) & $\gamma{=}1$, $G_4$ damp & $\gamma{\equiv}1$ & $G_4$ only & 0 / 60 & 473 & 0.90 & 478 & 0.589$^*$ & 102.01 \\
 & $\gamma{=}1$, all damp & $\gamma{\equiv}1$ & all & 0 / 468 & 473 & 0.47 & 607 & 0.523$^*$ & 102.46 \\
 & \wfsis{} & $G_4$-Breg & $G_4$ only & 60 / 60 & 476 & 0.07 & 5{,}960 & 1.822 & 102.96 \\
 & WF-SIS, all damp & $G_4$-Breg & all & 60 / 468 & 476 & 0.08 & 3{,}934 & 3.262 & 103.56 \\
 & \wfgthree{} & $\gamma{\equiv}3/4$ & all & 468 / 468 & 521 & \textbf{4.48} & \textbf{69.1} & \textbf{0.205} & 102.75 \\
\midrule
\texttt{bcsstk01\_w} & $\gamma{=}1$, no damp & $\gamma{\equiv}1$ & none & 0 / 0 & 655 & 0.37 & 501 & --- & 856.66 \\
($512{\times}16$) & $\gamma{=}1$, $G_4$ damp & $\gamma{\equiv}1$ & $G_4$ only & 0 / 89 & 655 & 0.17 & 1{,}203 & --- & 857.05 \\
 & $\gamma{=}1$, all damp & $\gamma{\equiv}1$ & all & 0 / 400 & 655 & 0.49 & 398 & --- & 856.94 \\
 & \wfsis{} & $G_4$-Breg & $G_4$ only & 89 / 89 & 156 & 36.3 & 3.27 & --- & 857.44 \\
 & WF-SIS, all damp & $G_4$-Breg & all & 89 / 400 & 156 & \textbf{42.4} & \textbf{2.39} & --- & 857.46 \\
 & \wfgthree{} & $\gamma{\equiv}3/4$ & all & 400 / 400 & 168 & 40.6 & 2.94 & --- & 857.49 \\
\midrule
\texttt{Trefethen\_500\_w} & $\gamma{=}1$, no damp & $\gamma{\equiv}1$ & none & 0 / 0 & 800 & 11.3 & 49.7 & --- & 3499.67 \\
($128{\times}16$) & $\gamma{=}1$, $G_4$ damp & $\gamma{\equiv}1$ & $G_4$ only & 0 / 43 & 800 & 4.43 & 160 & --- & 3499.77 \\
 & $\gamma{=}1$, all damp & $\gamma{\equiv}1$ & all & 0 / 8{,}478 & 800 & 0.50 & 1{,}541 & --- & 3500.45 \\
 & \wfsis{} & $G_4$-Breg & $G_4$ only & 43 / 43 & 69 & 51.9 & 71.4 & --- & 3500.06 \\
 & WF-SIS, all damp & $G_4$-Breg & all & 43 / 8{,}478 & 69 & 72.7 & 41.7 & --- & 3500.04 \\
 & \wfgthree{} & $\gamma{\equiv}3/4$ & all & 8{,}478 / 8{,}478 & 74 & \textbf{86.8} & \textbf{17.3} & --- & 3500.07 \\
\midrule
\texttt{d3\_n500\_ln2.0} & $\gamma{=}1$, no damp & $\gamma{\equiv}1$ & none & 0 / 0 & 170 & 6.36 & \textbf{443} & --- & 509.27 \\
($128{\times}16$) & $\gamma{=}1$, $G_4$ damp & $\gamma{\equiv}1$ & $G_4$ only & 0 / 4 & 170 & \textbf{6.78} & 460 & --- & 509.40 \\
 & $\gamma{=}1$, all damp & $\gamma{\equiv}1$ & all & 0 / 1{,}503 & 170 & 0.18 & 17{,}481 & --- & 510.02 \\
 & \wfsis{} & $G_4$-Breg & $G_4$ only & 4 / 4 & 169 & 4.96 & 550 & --- & 509.45 \\
 & WF-SIS, all damp & $G_4$-Breg & all & 4 / 1{,}503 & 169 & 3.34 & 851 & --- & 509.47 \\
 & \wfgthree{} & $\gamma{\equiv}3/4$ & all & 1{,}503 / 1{,}503 & 166 & 0.05 & 51{,}100 & --- & 502.59 \\
\midrule
\texttt{Trefethen\_500\_u} & $\gamma{=}1$, no damp & $\gamma{\equiv}1$ & none & 0 / 0 & 25 & \textbf{90.0} & \textbf{12.3} & --- & 932.80 \\
($128{\times}16$) & $\gamma{=}1$, $G_4$ damp & $\gamma{\equiv}1$ & $G_4$ only & 0 / 0 & 25 & 89.9 & 12.5 & --- & 932.81 \\
 & $\gamma{=}1$, all damp & $\gamma{\equiv}1$ & all & 0 / 8{,}478 & 25 & 48.6 & 110 & --- & 932.79 \\
 & \wfsis{} & $G_4$-Breg & $G_4$ only & 0 / 0 & 25 & 89.7 & 12.8 & --- & 932.83 \\
 & WF-SIS, all damp & $G_4$-Breg & all & 0 / 8{,}478 & 25 & 48.4 & 110 & --- & 932.84 \\
 & \wfgthree{} & $\gamma{\equiv}3/4$ & all & 8{,}478 / 8{,}478 & 25 & 42.0 & 172 & --- & 932.88 \\
\bottomrule
\end{tabular}
\par\vspace{2pt}
\raggedright\footnotesize $^*$On \texttt{grid\_16x16\_w}, ($\gamma{=}1$, $G_4$ damp) and ($\gamma{=}1$, all damp) underestimate exact $\log Z = 102.83$ by $0.36$--$0.82$\,nat across the 16 replicates, whereas uniform \wfgthree{} achieves both low RMSE ($0.205$) and near-zero bias ($\log\bar{Z} = 102.75$).
\end{table}

\subsection{Performance Profiles Across Graph Families}
\begin{figure}[!htbp]
  \centering
  \includegraphics[width=\textwidth]{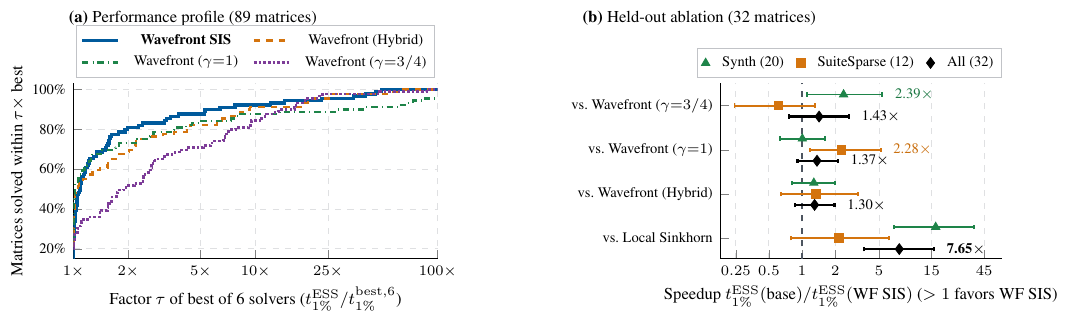}
  \caption{\textbf{Performance profiles and held-out comparisons across graph families} (pooled projected cost $t_{1\%}^{\mathrm{ESS}}$).
  \textbf{(a)}~Dolan--Mor\'e performance profile across all $89$ development matrices using the unified $6$-method minimum denominator from \Cref{tab:internal-89} (four core curves shown for legibility): \wfsis{} attains the lowest $\text{p90} = 5.50\times$ and lowest worst-case ratio ($\max = 49.2\times$), compared with \wfgthree{} ($\text{p90}{=}14.0\times$, $\max{=}86.8\times$) and \wfgone{} ($\text{p90}{=}29.9\times$, $\max{=}1{,}051\times$).
  \textbf{(b)}~Held-out ablation on $32$ matrices (pooled $t_{1\%}^{\mathrm{ESS}}$ ratio $>1$ favors \wfsis{}): fixed scalars are slower on opposite regimes (\wfgthree{} by $2.39\times$ on synthetic; \wfgone{} by $2.28\times$ on SuiteSparse); for the three Wavefront variants, the aggregate 95\% CIs across all $32$ held-out matrices include $1$, while \wfsis{} beats equal-backend Local Sinkhorn by $7.65\times$.}
  \label{fig:app-internal}
\end{figure}

\Cref{fig:app-internal} shows the Dolan--Mor\'e performance profile across all 89 development matrices (normalized per matrix by the minimum across all six methods in \Cref{tab:internal-89}) alongside the held-out internal ablation forest plot, and \Cref{tab:app-89} reports per-regime pooled projected-cost speedups including Uncentered $G_4$.

\begin{table}[!htbp]
\centering
\caption{\textbf{Projected cost ratios by graph family on the $89$-matrix development suite.} Per-regime pooled projected-cost speedups ($t_{1\%}^{\mathrm{ESS}}(\text{ablation})/t_{1\%}^{\mathrm{ESS}}(\text{\wfsis{}})$, $>1$ favors \wfsis{}). The rightmost column compares against Uncentered $G_4$ under identical $G_4$ routing (which requires exponential multipliers $e^{(1-\gamma_e)/2}$ and reaches $6.91\times$ degradation on \texttt{s5104} vs.\ $1.58\times$ max for \wfsis{} on Large High-Girth Cores).}
\label{tab:app-89}
\small
\setlength{\tabcolsep}{3.5pt}
\begin{tabular}{@{}lccccc@{}}
\toprule
 & & vs.\ \wfhyb{} & vs.\ \wfgone{} & vs.\ \wfgthree{} & vs.\ Uncentered $G_4$ \\
Internal Regime & $N$ & [95\% CI] & [95\% CI] & [95\% CI] & [95\% CI] \\
\midrule
Synthetic Families & 30 & 1.10$\times$ [0.85, 1.43] & 1.03$\times$ [0.76, 1.40] & \textbf{2.21$\times$} [\textbf{1.44, 3.38}] & 0.86$\times$ [0.66, 1.07] \\
SuiteSparse & 31 & 1.03$\times$ [0.75, 1.44] & 1.45$\times$ [0.99, 2.38] & \textbf{1.51$\times$} [\textbf{1.12, 2.06}] & 1.01$\times$ [0.87, 1.19] \\
Exact-Truth Bands \& Grids & 16 & 1.49$\times$ [0.97, 2.46] & \textbf{2.35$\times$} [\textbf{1.19, 5.49}] & 0.32$\times$ [0.15, 0.63] & 1.41$\times$ [0.84, 2.49] \\
Large High-Girth Cores & 12 & 1.40$\times$ [0.84, 2.46] & 1.04$\times$ [0.86, 1.29] & \textbf{8.47$\times$} [\textbf{3.68, 17.7}] & 0.84$\times$ [0.39, 1.52] \\
\textbf{All 89 Internal} & \textbf{89} & 1.18$\times$ [0.98, 1.42] & \textbf{1.35$\times$} [\textbf{1.08, 1.75}] & \textbf{1.64$\times$} [\textbf{1.20, 2.24}] & 0.99$\times$ [0.83, 1.17] \\
\bottomrule
\end{tabular}
\end{table}

\subsection{Implementation Costs and Proposal Accuracy}
\Cref{tab:app-numba} separates sparse data-structure engineering from algorithmic proposal quality on 30 synthetic matrices ($n \in \{60, 120, 240\}$, 5 families, Numba backend). Data-structure compacting alone accounts for $1.22\times$, whereas replacing Local Sinkhorn with localized cavity BP on the identical Numba backend delivers $10.6\times$--$13.3\times$ projected speedups (and beats equal-budget fixed-sweep BP by $2.10\times$--$2.63\times$ across all 30 matrices). \Cref{tab:app-oracle} reports the 12-proposal breakdown against exact subset-DP conditionals $p_t^\star(\cdot \mid H_{t-1})$ across 15 small graphs ($n{=}16$, 240 exact posterior trajectories).

\begin{table}[!htbp]
\centering
\caption{\textbf{Comparison of sampling methods using the same computational backend.} Geometric-mean pooled projected cost $t_{1\%}^{\mathrm{ESS}}$ across $30$ synthetic matrices on Numba. The data-structure group compares Legacy vs.\ Compact Local Sinkhorn ($K{=}0$, no root degree-2 contraction; reference: Legacy); the proposal group compares Local Sinkhorn ($K{=}0, 12$), Fixed-Sweep BP, \wfgone{}, and \wfhyb{} ($K{=}12$; reference: Local Sinkhorn $K{=}12$).}
\label{tab:app-numba}
\small
\setlength{\tabcolsep}{5.0pt}
\begin{tabular}{@{}llrrr@{}}
\toprule
Isolation Group & Method & Gmean $t_{1\%}^{\mathrm{ESS}}$ (s) & Speedup vs.\ Group Ref & Mean ESS\% \\
\midrule
\multirow{2}{*}{\shortstack[l]{Data-Structure Isolation\\($K{=}0$, no root deg-2)}}
 & Legacy Local Sinkhorn & 1{,}171 & 1.00$\times$ (ref) & 3.10\% \\
 & Compact Local Sinkhorn & 958 & 1.22$\times$ & 3.80\% \\
\midrule
\multirow{5}{*}{\shortstack[l]{Proposal Isolation\\(Same Numba Backend)}}
 & Local Sinkhorn ($K{=}0$) & 912 & 0.83$\times$ & 3.91\% \\
 & Local Sinkhorn ($K{=}12$) & 761 & 1.00$\times$ (ref) & 4.56\% \\
 & Fixed-Sweep BP ($K{=}12$) & 151 & 5.05$\times$ & 26.3\% \\
 & \wfgone{} ($K{=}12$) & \textbf{57.2} & \textbf{13.3$\times$} & 25.6\% \\
 & \wfhyb{} ($K{=}12$) & 71.7 & 10.6$\times$ & \textbf{26.5\%} \\
\bottomrule
\end{tabular}
\end{table}

\begin{table}[!htbp]
\centering
\caption{\textbf{Divergence between proposal distributions and exact conditionals.} Exact $n{=}16$ oracle stepwise divergence across five synthetic families ($15$ graphs, $240$ exact posterior trajectories): macro-averaged bulk ($m_{\mathrm{rem}} > 8$) KL, bulk $\chi^2$, all-step $\chi^2$, trajectory log-product $\sum_t \log(1+\chi^2_t)$, and per-family bulk $\chi^2$.}
\label{tab:app-oracle}
\footnotesize
\setlength{\tabcolsep}{3.2pt}
\begin{tabular}{@{}lrrrrrrrrr@{}}
\toprule
Proposal Rule & Bulk KL & Bulk $\chi^2$ & All $\chi^2$ & $\sum\log(1{+}\chi^2)$ & \texttt{3core\_u} & \texttt{3core\_ln} & \texttt{wdense} & \texttt{geom} & \texttt{stiff} \\
\midrule
Static Sinkhorn & 0.09705 & 0.14897 & 0.13279 & 1.5671 & 0.0343 & 0.2145 & 0.2512 & 0.0938 & 0.1510 \\
Local Sinkhorn & 0.08443 & 0.12104 & 0.09266 & 1.1960 & 0.0089 & 0.1809 & 0.2178 & 0.0676 & 0.1300 \\
Frozen Root BP & 0.04034 & 0.14572 & 0.29250 & 1.5711 & 0.0344 & 0.2194 & 0.3511 & 0.0566 & 0.0671 \\
Fixed-Sweep BP & 0.02473 & 0.33537 & 0.75274 & 2.4611 & 0.0040 & 0.6512 & 0.8087 & 0.0429 & 0.1700 \\
\wfgone{} & 0.02524 & 0.30965 & 0.67944 & 2.4432 & \textbf{0.0035} & 0.5887 & 0.7479 & 0.0420 & 0.1661 \\
\wfhyb{} & 0.02524 & 0.30965 & 0.67892 & 2.4372 & \textbf{0.0035} & 0.5887 & 0.7479 & 0.0420 & 0.1661 \\
\wfgthree{} & 0.01320 & \textbf{0.02432} & \textbf{0.02636} & \textbf{0.3480} & 0.0059 & \textbf{0.0485} & \textbf{0.0330} & 0.0088 & \textbf{0.0254} \\
Wavefront ($\gamma{=}1/2$) & 0.03223 & 0.04866 & 0.03266 & 0.4255 & 0.0091 & 0.0882 & 0.0804 & 0.0177 & 0.0479 \\
Uncentered $G_4$ & 0.01300 & 0.08132 & 0.21880 & 1.3846 & 0.0030 & 0.1885 & 0.1698 & \textbf{0.0086} & 0.0368 \\
\textbf{\wfsis{}} (Bregman) & \textbf{0.01228} & 0.07416 & 0.20562 & 1.2930 & 0.0038 & 0.1658 & 0.1662 & 0.0090 & 0.0260 \\
Full BP Hybrid (150 sweeps) & 0.04275 & 1.07271 & 2.94164 & 4.3397 & 0.0029 & 1.9810 & 3.2490 & 0.0445 & 0.0862 \\
Full BP Bregman (150 sweeps) & 0.02192 & 0.57485 & 1.46844 & 2.5421 & 0.0028 & 0.7509 & 2.0805 & 0.0090 & 0.0310 \\
\bottomrule
\end{tabular}
\end{table}

\subsection{Sensitivity to Edge Selection}
\Cref{tab:app-shuf} reports edge-shuffling controls that keep exact per-block tier counts fixed across 3 shuffled seeds on both larger representative graphs (Panel~(a): permuting assigned tiers raises projected cost by $9.5\times$--$120\times$ across all five cyclic matrices while leaving zero-reweight \texttt{Trefethen\_500\_u} unchanged, though uniform $\gamma{=}3/4$ achieves the lowest cost on those five cyclic graphs) and six small mixed-topology exact-DP graphs (Panel~(b): \wfsis{} beats 3-seed count-matched shuffled controls on $5/6$ graphs in root marginal TV and $4/6$ in ESS and empirical relative RMSE).
\Cref{tab:app-switch} compares edge-local \wfsis{} against a post-hoc coarse Block Switch (applying uniform \wfgthree{} to any block with an edge $h_e \ge 0.25$, else \wfgone{}), and \Cref{tab:app-ho-weighted} details all four unseen weighted SuiteSparse held-out graphs.

On the $10$ held-out matrices where zero edges are reweighted, \wfsis{} and \wfgone{} execute identical operators on independent random streams; their cross-stream cost ratios span $[0.982, 1.155]$ on the $4$ high-ESS binary graphs and $[0.245, 6.475]$ on the $6$ lower-ESS heavy-tailed weighted graphs.

\begin{table}[!htbp]
\centering
\caption{\textbf{Effect of shuffling fractional Bethe coefficients across edges.} Controls preserve exact per-block tier counts across $3$ shuffled seeds. \textbf{(a)}~Six larger representative graphs: pooled projected $t_{1\%}^{\mathrm{ESS}}$ (s) (ratio vs.\ \wfsis{} in parentheses), plus empirical relative RMSE vs.\ exact permanents on the two weighted exact-truth matrices ($^\dagger,^\ddagger$); uniform $\gamma{=}3/4$ achieves the lowest cost on the five cyclic graphs. \textbf{(b)}~Six small mixed-topology graphs ($n \in \{12, 14\}, K{=}0$, exact DP truth; bold marks the pairwise winner between \wfsis{} and Shuffled, with global $\gamma{=}3/4$ shown as reference).}
\label{tab:app-shuf}
\footnotesize
\setlength{\tabcolsep}{4.0pt}
\begin{tabular}{@{}lrrrr@{}}
\toprule
\multicolumn{5}{@{}l}{\textbf{(a) Larger representative graphs} (pooled projected $t_{1\%}^{\mathrm{ESS}}$, s)} \\
Matrix & \%Rewt & WF-SIS & Shuffled (3-seed) & $\gamma{=}3/4$ \\
\midrule
\texttt{will57\_u} & 12.7\% & 1.18 & 15.2 (12.9$\times$) & 0.50 \\
\texttt{bcsstk01\_w} & 22.3\% & 3.05 & 136 (44.7$\times$) & 2.54 \\
\texttt{Trefethen\_500\_w} & 0.51\% & 60.8 & 858 (14.1$\times$) & 16.4 \\
\texttt{banded\_n100\_w}$^\dagger$ & 13.6\% & 15.1 & 1{,}814 (120$\times$) & 2.45 \\
\texttt{grid\_16x16\_w}$^\ddagger$ & 12.8\% & 261 & 2{,}479 (9.5$\times$) & 80.3 \\
\texttt{Trefethen\_500\_u} & 0.0\% & 13.0 & 13.2 (1.01$\times$) & 220 \\
\bottomrule
\end{tabular}
\\[3pt]
{\footnotesize Exact-permanent empirical relative RMSE ($\gamma{=}1$ / WF-SIS / $\gamma{=}3/4$): $^\dagger$\texttt{banded\_n100\_w} $1.862 / 0.130 / 0.056$; $^\ddagger$\texttt{grid\_16x16\_w} $5.660 / 0.488 / 0.259$.}
\\[6pt]
\setlength{\tabcolsep}{2.8pt}
\begin{tabular}{@{}lcccccccccc@{}}
\toprule
\multicolumn{11}{@{}l}{\textbf{(b) Small mixed-topology exact-DP graphs} ($n \in \{12, 14\}, K{=}0$, $4{,}096$ draws)} \\
Graph ($n$, pocket) & Tiers & \multicolumn{3}{c}{Root Marginal TV ($\downarrow$)} & \multicolumn{3}{c}{$K{=}0$ ESS\% ($\uparrow$)} & \multicolumn{3}{c}{Empirical Rel.\ RMSE ($\downarrow$)} \\
\cmidrule(lr){3-5}\cmidrule(lr){6-8}\cmidrule(lr){9-11}
 & $(g_1, g_{3/4}, g_{1/2})$ & WF-SIS & Shuffled & $\gamma{=}3/4$ & WF-SIS & Shuffled & $\gamma{=}3/4$ & WF-SIS & Shuffled & $\gamma{=}3/4$ \\
\midrule
\texttt{mixed\_n12\_p4\_s0} & $(30, 14, 0)$ & \textbf{0.0523} & 0.0621 & 0.0472 & 11.7 & \textbf{19.7} & 81.8 & \textbf{0.0987} & 0.1178 & 0.0279 \\
\texttt{mixed\_n12\_p4\_s1} & $(33, 11, 0)$ & \textbf{0.0397} & 0.0729 & 0.0365 & 9.6 & \textbf{19.9} & 83.1 & 0.1351 & \textbf{0.1010} & 0.0223 \\
\texttt{mixed\_n12\_p6\_s2} & $(33, 13, 0)$ & \textbf{0.0367} & 0.0522 & 0.0461 & \textbf{40.1} & 27.8 & 81.8 & \textbf{0.0422} & 0.0798 & 0.0184 \\
\texttt{mixed\_n14\_p6\_s3} & $(34, 18, 0)$ & \textbf{0.0587} & 0.0618 & 0.0620 & \textbf{22.6} & 12.4 & 72.7 & \textbf{0.0989} & 0.7123 & 0.0208 \\
\texttt{mixed\_n14\_p6\_s4} & $(45, 7, 0)$ & \textbf{0.0577} & 0.0587 & 0.0500 & \textbf{16.7} & 9.1 & 79.2 & \textbf{0.0773} & 0.1408 & 0.0193 \\
\texttt{mixed\_n14\_p4\_s5} & $(33, 17, 0)$ & 0.0562 & \textbf{0.0526} & 0.0532 & \textbf{10.6} & 9.0 & 78.1 & 0.1243 & \textbf{0.1170} & 0.0316 \\
\bottomrule
\end{tabular}
\end{table}

\begin{table}[!htbp]
\centering
\caption{\textbf{Edge-level and block-level reweighting.} Two-sided comparison of \wfsis{} vs.\ Block Switch (defined post hoc as a coarse alternative that applies uniform \wfgthree{} if any edge in a block has $h_e \ge 0.25$, else \wfgone{}) across Main~89 and Held-Out~32 ($t_{1\%}^{\mathrm{ESS}}(\text{switch})/t_{1\%}^{\mathrm{ESS}}(\text{\wfsis{}})$, $>1$ favors \wfsis{}).}
\label{tab:app-switch}
\footnotesize
\setlength{\tabcolsep}{4.0pt}
\begin{tabular}{@{}lcccc@{}}
\toprule
Benchmark Suite & $N$ & Speedup [95\% CI] & Worst Block-Switch Regressions & Dominant Regime \\
\midrule
Main Suite (All) & 89 & 0.99$\times$ [0.77, 1.28] & \texttt{s5105} ($86.8\times$), \texttt{s5204} ($48.1\times$) & Parity overall \\
\quad Synthetic Families & 30 & 1.03$\times$ [0.83, 1.32] & --- & Slight edge-local edge \\
\quad SuiteSparse & 31 & 1.07$\times$ [0.87, 1.35] & \texttt{dwt\_503\_u} ($9.1\times$) & Slight edge-local edge \\
\quad Exact-Truth Bands \& Grids & 16 & 0.32$\times$ [0.15, 0.62] & --- & Block switch faster ($3.1\times$) \\
\quad Large High-Girth Cores & 12 & \textbf{3.31$\times$} [\textbf{1.36, 9.01}] & \texttt{s5105} ($86.8\times$), \texttt{s5204} ($48.1\times$) & \wfsis{} faster ($3.3\times$) \\
Held-Out (All) & 32 & 0.70$\times$ [0.46, 1.08] & \texttt{west0067\_w}, \texttt{bcsstk03\_w} & CI spans $1.0$ \\
\quad Reweighted Subset & 22 & 0.61$\times$ [0.35, 1.03] & \texttt{west0067\_w}, \texttt{bcsstk03\_w} & CI spans $1.0$ \\
\bottomrule
\end{tabular}
\end{table}

\begin{table}[!htbp]
\centering
\caption{\textbf{Results on held-out weighted SuiteSparse matrices.} Per-matrix breakdown of all four unseen weighted SuiteSparse held-out graphs ($>1$ favors \wfsis{}). The AWF column uses cross-batch projected cost $t_{1\%}^{\mathrm{batch}}$, whereas the three internal reweighting columns use pooled trajectory projected cost $t_{1\%}^{\mathrm{ESS}}$.}
\label{tab:app-ho-weighted}
\footnotesize
\setlength{\tabcolsep}{4.0pt}
\begin{tabular}{@{}lcrrrr@{}}
\toprule
 & & Cross-Batch ($t_{1\%}^{\mathrm{batch}}$) & \multicolumn{3}{c}{Pooled Trajectory ($t_{1\%}^{\mathrm{ESS}}$)} \\
\cmidrule(lr){3-3}\cmidrule(lr){4-6}
Unseen Weighted Matrix & Reweighted ($\gamma_e{<}1$) & vs.\ AWF & vs.\ WF ($\gamma{=}1$) & vs.\ WF ($\gamma{=}3/4$) & vs.\ WF (Hybrid) \\
\midrule
\texttt{west0067\_w} & 16 / 290 (5.5\%) & 0.08$\times$ & 8.77$\times$ & 0.028$\times$ & 0.29$\times$ \\
\texttt{bcsstk03\_w} & 170 / 640 (26.6\%) & 10.2$\times$ & 1.97$\times$ & 0.026$\times$ & 0.28$\times$ \\
\texttt{nos4\_w} & 113 / 573 (19.7\%) & 73.7$\times$ & 78.5$\times$ & 2.19$\times$ & 46.8$\times$ \\
\texttt{bcsstk02\_w} & 4 / 4{,}356 (0.1\%) & 24.9$\times$ & 4.34$\times$ & 1.67$\times$ & 2.91$\times$ \\
\bottomrule
\end{tabular}
\end{table}

\FloatBarrier
\section{Additional Results on Landmark Registration}
\label{app:bio}

\subsection{Comparison with Exact Dynamic Programming}
\begin{figure}[!htbp]
  \centering
  \includegraphics[width=\textwidth]{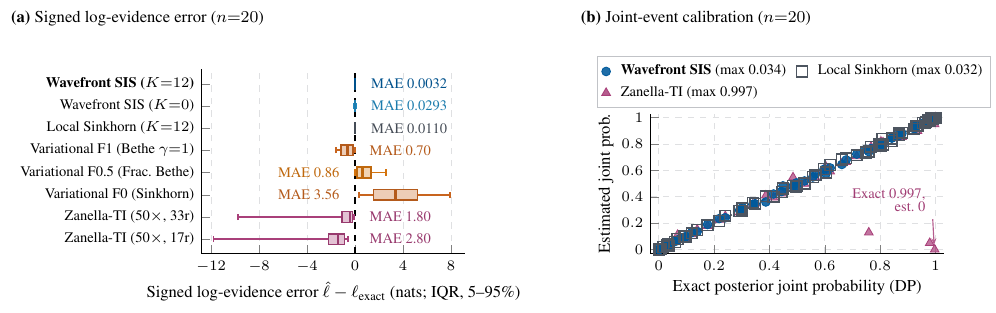}
  \caption{\textbf{Log-evidence errors and joint probabilities in landmark registration} ($n{=}20$, $72$ settings: $6$ worms $\times$ $12$ registration settings).
  \textbf{(a)}~Signed log-evidence error distribution $\hat{\ell} - \ell_{\mathrm{exact}}$ per method across $72$ settings (median, IQR, and 5--95\% interval): deterministic free-energy bounds show large opposite-signed bias and equal-wall $50\times$-step Zanella-TI retains negative bias, while \wfsis{} centers near zero.
  \textbf{(b)}~Estimated vs.\ exact posterior joint probabilities under each registration model across $72$ settings: \wfsis{} ($K{=}12$) and Local Sinkhorn ($K{=}12$) track $y{=}x$ ($\max|\text{err}| \approx 0.034$), whereas 33-rung $50\times$-step Zanella-TI assigns probability $0$ to an event whose exact probability is $0.997$ ($\max|\text{err}| = 0.997$); deterministic bounds omit joint events.}
  \label{fig:app-bio-full}
\end{figure}

All $n{\in}\{14, 20, 28, 40\}$ subgraphs are extracted from the same 6 real acquired \emph{C.~elegans} NeuroPAL head point clouds (WormND dataset).
\Cref{fig:app-bio-full} and \Cref{tab:app-bio20-full} provide the complete two-panel diagnostic plot and full method/metric breakdown at $n{=}20$ (including Fractional Bethe F0.5, 17-rung Zanella-TI, worst pairwise log-Bayes-factor error, and MAP agreement, condensed in main-text \Cref{tab:neuropal}), and \Cref{tab:app-bio14} reports the full $n{=}14$ audit across the same 6 worms and 12 registration settings ($72$ settings).
Note that SIS is exact-support unbiased for the permanent of the sparsified input matrix passed to the sampler, whereas exact ground-truth calibration comes from exact DP on the unsparsified full Gaussian matrix; our sparsification preprocessing certifies a relative omitted-mass upper bound below $10^{-12}$ (at most $1.5\times 10^{-14}$ across all $72$ settings at $n{=}20$ and $<10^{-275}$ at $n{=}14$).
Even under purely sequential $K{=}0$ sampling, \wfsis{} halves log-evidence MAE over Local Sinkhorn at $n{=}14$ with higher median ESS while remaining two orders of magnitude more accurate than deterministic free-energy bounds and equal-budget Zanella-TI.

\begin{table}[!htbp]
\centering
\caption{\textbf{Evidence estimation and MAP registration on NeuroPAL data ($n{=}20$).} Complete exact-DP audit across $72$ settings ($6$ worms $\times$ $12$ registration settings with injected axial shifts; exact DP runs in $26.9$\,ms/setting). Max\,BF: worst pairwise log-Bayes-factor error; MAP: exact-DP registration-MAP agreement (/6 worms); Joint MAE ($\times 10^{-2}$): 2-neuron joint-event MAE. Zanella-TI uses $50\times$ transitions ($614{,}400$/setting) over $17$ or $33$ rungs. Bold marks best approximate method per group.}
\label{tab:app-bio20-full}
\footnotesize
\setlength{\tabcolsep}{4.0pt}
\begin{tabular}{@{}lrrrrrr@{}}
\toprule
 & \multicolumn{4}{c}{Log-evidence (nat)} & Joint ($10^{-2}$) & \\
\cmidrule(lr){2-5}\cmidrule(lr){6-6}
Method ($n{=}20$) & Signed & MAE & Max\,BF & MAP & MAE & ms/setting \\
\midrule
Exact DP (truth) & 0.000 & 0.0000 & 0.00 & 6/6 & 0.00 & 26.9 \\
\midrule
\wfsis{} ($K{=}12$) & $+0.001$ & \textbf{0.0032} & \textbf{0.07} & \textbf{6/6} & \textbf{0.64} & 1{,}024 \\
\wfsis{} ($K{=}0$) & $+0.000$ & 0.0293 & 0.44 & \textbf{6/6} & 1.57 & 53.8 \\
Local Sinkhorn ($K{=}12$) & $-0.003$ & 0.0110 & 0.09 & \textbf{6/6} & 0.74 & 1{,}004 \\
Local Sinkhorn ($K{=}0$) & $-0.002$ & 0.0256 & 0.20 & \textbf{6/6} & 0.94 & \textbf{52.6} \\
\midrule
Sinkhorn (F0) & $+3.559$ & 3.5589 & 7.88 & 4/6 & n/a & \textbf{5.9} \\
Fractional Bethe (F0.5) & $+0.857$ & 0.8570 & 3.03 & 5/6 & n/a & 28.5 \\
Bethe (F1) & $-0.697$ & \textbf{0.6967} & \textbf{1.73} & \textbf{6/6} & n/a & 25.9 \\
\midrule
Zanella-TI ($50\times$, 17r) & $-2.801$ & 2.8010 & 23.5 & \textbf{6/6} & \textbf{2.71} & \textbf{1{,}150} \\
Zanella-TI ($50\times$, 33r) & $-1.795$ & \textbf{1.7952} & \textbf{14.0} & 5/6 & 4.57 & 1{,}167 \\
\bottomrule
\end{tabular}
\end{table}

\begin{table}[!htbp]
\centering
\caption{\textbf{Evidence and posterior accuracy on smaller NeuroPAL instances ($n{=}14$).} Complete exact-DP audit across $72$ settings ($6$ worms $\times$ $12$ registration settings; exact DP runs in $0.38$\,ms/setting). Bold marks best approximate method per group.}
\label{tab:app-bio14}
\footnotesize
\setlength{\tabcolsep}{2.8pt}
\begin{tabular}{@{}lrrrrrrrr@{}}
\toprule
Method ($n{=}14$) & Signed & MAE & Max\,BF & MAP & JE\,MAE ($10^{-2}$) & Marg.\ TV ($10^{-2}$) & Med.\ ESS\% & ms/set \\
\midrule
Exact DP (truth) & 0.000 & 0.0000 & 0.000 & 6/6 & 0.00 & --- & --- & 0.38 \\
\midrule
\wfsis{} ($K{=}12$) & $-0.002$ & \textbf{0.0021} & \textbf{0.047} & \textbf{6/6} & 0.70 & 0.32 & \textbf{100.0\%} & 1{,}150 \\
\wfsis{} ($K{=}0$) & $-0.004$ & 0.0090 & 0.119 & \textbf{6/6} & 1.00 & 0.58 & 92.6\% & 42.6 \\
Local Sinkhorn ($K{=}12$) & $-0.002$ & 0.0068 & 0.059 & \textbf{6/6} & \textbf{0.65} & \textbf{0.30} & 95.9\% & 1{,}133 \\
Local Sinkhorn ($K{=}0$) & $-0.001$ & 0.0174 & 0.159 & \textbf{6/6} & 0.71 & 0.31 & 64.5\% & \textbf{41.9} \\
\midrule
Sinkhorn (F0) & $+1.970$ & 1.9697 & 5.519 & 5/6 & n/a & 7.99 & --- & \textbf{1.9} \\
Fractional Bethe (F0.5) & $+0.384$ & \textbf{0.3842} & 1.931 & \textbf{6/6} & n/a & \textbf{2.92} & --- & 10.5 \\
Bethe (F1) & $-0.407$ & 0.4073 & \textbf{1.426} & \textbf{6/6} & n/a & 3.43 & --- & 11.7 \\
\midrule
Zanella-TI ($1\times$, 12k) & $-1.842$ & 1.9747 & 26.222 & \textbf{6/6} & 11.00 & 4.56 & --- & \textbf{13.4} \\
Zanella-TI ($50\times$, 17r, 614k) & $-1.208$ & 1.2083 & 8.593 & \textbf{6/6} & 3.95 & 1.40 & --- & 572 \\
Zanella-TI ($50\times$, 33r, 614k) & $-0.496$ & \textbf{0.5063} & \textbf{7.597} & \textbf{6/6} & \textbf{2.45} & \textbf{0.89} & --- & 578 \\
\bottomrule
\end{tabular}
\end{table}
\FloatBarrier

\subsection{Runtime and Scalability}
\label{app:bio-beyond-dp}

To locate where unbiased SIS overtakes exact subset DP and test scaling past DP tractability, we evaluate the same six real \emph{C.~elegans} WormND point clouds at $n{=}28$ (12 settings: scales $\{1.0, 1.6\}$ at each worm's true axial shift, median active core $m_c{=}28$) and $n{=}40$ (all 72 settings, median $m_c{=}40$).
At $n{=}28$ (\Cref{tab:app-bio28}), single-threaded full-Gaussian Kuhn--Munkres dual-shifted subset DP ($2.0$\,GB RAM; forward/reverse agreement $\le 1.05{\times}10^{-15}$) is already an order of magnitude slower than \wfsis{} ($K{=}12$) and over $100\times$ slower than purely sequential $K{=}0$, while \wfsis{} ($K{=}12$) maintains $3.5\times$ lower log-evidence MAE than Local Sinkhorn.
At $n{=}40$ (\Cref{tab:app-bio40}), exact subset DP is intractable ($40 \cdot 2^{40} \approx 4.4{\times}10^{13}$ operations), so we avoid treating any sampler as ground truth and audit against the unconditional Gurvits--Bethe certified lower bound $-F_1(\beta) - \log(40!) \le \ell_{\mathrm{exact}}$ (rounded row/column residuals $\le 1.11{\times}10^{-15}$, relative omitted mass $\le 9.3{\times}10^{-15}$).
Every unbiased SIS variant clears this certified bound on all $72$ settings and recovers all six injected axial shifts---with \wfsis{} ($K{=}12$) achieving roughly $3\times$ the median ESS and less than half the cross-batch SE of Local Sinkhorn---whereas 33-rung Zanella-TI violates the certified bound on $47/72$ settings (median deficit $8.09$\,nat when below, up to $69.2$\,nat) despite higher runtime.

\begin{table}[!htbp]
\centering
\caption{\textbf{Runtime and accuracy relative to exact dynamic programming ($n{=}28$).} We compare the methods on $12$ settings ($6$ worms $\times$ scales $\{1.0, 1.6\}$; median $m_c{=}28$; $0.0$ replay error). Exact full-Gaussian DP requires $13.0$\,s/setting for $\log Z$ ($16.0$\,s with the 2-neuron joint query). $<\mathrm{LB}$ counts settings below the certified Gurvits--Bethe F1 lower bound (the F1 Gurvits--Bethe bound itself lies below the exact value in all $12$ settings, as required). Bold marks best approximate method per group.}
\label{tab:app-bio28}
\footnotesize
\setlength{\tabcolsep}{2.6pt}
\begin{tabular}{@{}lrrrrrrrr@{}}
\toprule
Method ($n{=}28$) & Signed & MAE & Max\,Err & Joint MAE ($10^{-2}$) & Med.\ ESS\% & $<\mathrm{LB}\,(\downarrow)$ & ms/set & Speedup vs.\ DP \\
\midrule
Exact DP (truth) & 0.0000 & 0.0000 & 0.000 & 0.00 & --- & 0/12 & 13{,}048$^\dagger$ & 1.00$\times$ \\
\midrule
\wfsis{} ($K{=}12$) & $-0.0036$ & \textbf{0.0104} & \textbf{0.033} & 0.93 & \textbf{83.8\%} & \textbf{0/12} & 778 & 16.8$\times$ \\
\wfsis{} ($K{=}0$) & $-0.0157$ & 0.0497 & 0.127 & 1.71 & 55.8\% & \textbf{0/12} & 107 & 121$\times$ \\
Local Sinkh.\ ($K{=}12$) & $+0.0101$ & 0.0365 & 0.087 & \textbf{0.84} & 57.5\% & \textbf{0/12} & 761 & 17.1$\times$ \\
Local Sinkh.\ ($K{=}0$) & $+0.0061$ & 0.0468 & 0.140 & 1.71 & 17.7\% & \textbf{0/12} & \textbf{93.5} & \textbf{140$\times$} \\
\midrule
Sinkhorn (F0) & $+6.1103$ & 6.1103 & 12.839 & n/a & --- & 0/12 & \textbf{12.2} & \textbf{1{,}072$\times$} \\
Fractional Bethe (F0.5) & $+1.5717$ & 1.5717 & 4.327 & n/a & --- & 0/12 & 103 & 126$\times$ \\
Bethe (F1) & $-1.1011$ & \textbf{1.1011} & \textbf{2.325} & n/a & --- & 0/12 (LB) & 122 & 107$\times$ \\
\midrule
Zanella-TI (33r, 184k) & $-2.4695$ & 2.5052 & 10.133 & 2.27 & --- & 5/12 & 641 & 20.4$\times$ \\
\bottomrule
\end{tabular}
\par\vspace{2pt}
\raggedright\footnotesize $^\dagger$Forward $\log Z$ only ($16{,}043$\,ms including the exact 2-neuron joint query, where \wfsis{} $K{=}12$ / $K{=}0$ are $20.6\times$ / $149\times$ faster).
\end{table}

\begin{table}[!htbp]
\centering
\caption{\textbf{Lower-bound checks and agreement across samplers on larger instances ($n{=}40$).} We evaluate $72$ settings ($6$ worms $\times$ $12$ registration settings; median $m_c{=}40$; $0.0$ replay error), where exact subset DP is impractical. $<\mathrm{LB}\,(\downarrow)$ counts settings below the unconditional Gurvits--Bethe F1 lower bound (rounded doubly-stochastic error $\le 1.11{\times}10^{-15}$, omitted mass $\le 9.3{\times}10^{-15}$). $\Delta\text{ vs.\ WF}$ and JE\,$\Delta$ report signed log-evidence and joint-event cross-consistency relative to \wfsis{} ($K{=}12$, median cross-batch SE $0.0226$\,nat), not exact ground truth. Bold marks best per group.}
\label{tab:app-bio40}
\footnotesize
\setlength{\tabcolsep}{2.6pt}
\begin{tabular}{@{}lrrrrrrrr@{}}
\toprule
Method ($n{=}40$) & Shift & $<\mathrm{LB}\,(\downarrow)$ & $\Delta\text{ vs.\ WF}$ & Med.\ ESS\% & Med.\ SE ($10^{-2}$) & JE\,$\Delta$ ($10^{-2}$) & BMA Acc & ms/set \\
\midrule
\wfsis{} ($K{=}12$) & \textbf{6/6} & \textbf{0/72} & $+0.000$ & \textbf{64.0\%} & \textbf{2.26} & 0.00 & 80.4\% & 943 \\
\wfsis{} ($K{=}0$) & \textbf{6/6} & \textbf{0/72} & $-0.029$ & 23.7\% & 5.11 & 2.37 & 80.4\% & 258 \\
Local Sinkh.\ ($K{=}12$) & \textbf{6/6} & \textbf{0/72} & $-0.000$ & 21.6\% & 5.45 & 2.21 & 80.4\% & 930 \\
Local Sinkh.\ ($K{=}0$) & \textbf{6/6} & \textbf{0/72} & $-0.019$ & 8.4\% & 8.45 & 3.06 & \textbf{80.8\%} & \textbf{236} \\
\midrule
Sinkhorn (F0) & \textbf{6/6} & 0/72 & $+9.726$ & --- & --- & n/a & \textbf{81.3\%} & \textbf{7.1} \\
Fractional Bethe (F0.5) & \textbf{6/6} & 0/72 & $+2.971$ & --- & --- & n/a & 80.4\% & 88.2 \\
Bethe (F1) & \textbf{6/6} & 0/72 (LB) & $-1.615$ & --- & --- & n/a & 80.4\% & 89.7 \\
\midrule
Zanella-TI (33r, 184k) & \textbf{6/6} & 47/72 & $-10.907$ & --- & --- & 10.88 & 79.2\% & 1{,}284 \\
\bottomrule
\end{tabular}
\end{table}

\FloatBarrier
\section{Comparisons with Other Sampling Methods}
\label{app:smc}

\subsection{Bethe-Twisted SMC on Challenging Instances}
To cross-verify heavy-tailed permanent estimates and evaluate closed-loop resampling on frustrated graphs, we tested a Feynman--Kac Bethe-Twisted SMC extension ($N{=}128$ particles, stride $\Delta m{=}8$, fixed $\gamma{=}3/4$, adaptive ESS resampling $\alpha{=}0.5$, $K{=}12$, dual-potential twist; \citealp{delmoral2004feynman,whiteley2016role}; empirically consistent with unbiasedness across $60$ small-graph configurations $\times 2{,}000$ replicates with $\max|z|{=}1.867$, pooled $z{=}-0.256$).
Compared against open-loop \wfgthree{} on 8 hard graphs, SMC speeds up $3/8$ instances by $\ge 3\times$ (\texttt{662\_bus}: $73.4\times$ $[10.8, 157]$), matches on 4 banded/grid instances ($0.62\times$--$2.33\times$), and suffers genealogical collapse on \texttt{irred\_d3\_n500\_ln2.0\_s5203} ($2.94$ surviving root ancestors, $0.368\times$).
\Cref{tab:app-ext-stress} compares Bethe-Twisted SMC against all five official \citet{elbek2026awf} AWF policies and official \citet{harviainen2024deepnis} DeepNIS on four targeted stress matrices (deterministic \#SAT counter Ganak~2.10.1 times out at $900$\,s on \texttt{662\_bus} and \texttt{685\_bus}).
\Cref{tab:app-tomo} adds a single 6-arm 32-round interleaved run on \texttt{MathWorks/tomography} ($n{=}500, \mathrm{nnz}{=}28{,}726$, unresolved in \citealp{elbek2026awf}): on \texttt{unit}, \wfsis{} reweights $0/28{,}684$ edges (matching \wfgone{} up to stream variation); on \texttt{abs}, all $32/32$ AWF batches fall below the certified Gurvits--Bethe lower bound $2963.21$ (best batch $-24.0$\,nat), while SMC and \wfsis{} have a paired CI spanning $1$ ($1.90\times$ $[0.67, 3.98]$), with SMC reproducibly estimating $\log\hat{Z}{=}2966.73$ ($14.6\text{k}$--$38.6\text{k}$\,s) versus $22\times$ inter-run dispersion for open-loop \wfsis{} ($20.3\text{k}$ vs.\ $443\text{k}$\,s across seeds).

\begin{table}[!htbp]
\centering
\caption{\textbf{Bethe-twisted SMC compared with AWF and DeepNIS.} Stress benchmarks comparing closed-loop Bethe-Twisted SMC (not open-loop \wfsis{}) against official AWF (default policy and range over the other four policies; ratios $>1$ favor SMC over $32$ primary rounds on the first three matrices) and official DeepNIS \citep{harviainen2024deepnis}; the final column summarizes certified-bound and accuracy diagnostics.}
\label{tab:app-ext-stress}
\footnotesize
\setlength{\tabcolsep}{2.2pt}
\begin{tabular}{@{}llll>{\raggedright\arraybackslash}p{3.4cm}@{}}
\toprule
Matrix (Cert.\ / Exact $\log Z$) & vs.\ AWF Default [95\% CI] & vs.\ Other 4 AWF & Official DeepNIS & Key Bound / Accuracy Diagnostic \\
\midrule
\texttt{662\_bus} ($[266.6, 471.1]$) & 29.2$\times$ [11.6, 68.7] & 30.6$\times$--93.7$\times$ & 0/48 positive; 30\,s TO & SMC $\log\bar{Z}=350.4$ (AWF $343.7$) \\
\texttt{685\_bus} ($[410.9, 603.3]$) & 6.85$\times$ [1.04, 15.7] & 6.67$\times$--20.9$\times$ & 0/48 positive; 30\,s TO & SMC $\log\bar{Z}=470.8$ (AWF $461.2$) \\
\texttt{s5303} ($\ge 780.93$) & 5.42$\times$ [0.95, 9.82] & 112/112 $<$ LB & 0/10{,}640 positive & AWF max $677.6$ ($-103.4$); WF $809.8$, SMC $806.5$ \\
\texttt{banded\_n100\_ln1.5} ($162.54$) & 1{,}075$\times$ [198, 1{,}799] & 81.4$\times$--224$\times$ & 6.89\% vs.\ 9.85\% RMSE$^\dagger$ & AWF 375\% RMSE; DeepNIS init 814 vs.\ 13.2\,ms \\
\bottomrule
\end{tabular}
\par\vspace{2pt}
\raggedright\footnotesize $^\dagger$Protocol on \texttt{banded\_n100\_ln1.5}: $64$ serial equal-wall $26$\,ms batches; DeepNIS projected cost ratio $0.811$ $[0.576, 1.20]$ relative to SMC, excluding DeepNIS's $814$\,ms initialization. Positive denotes positive estimates; TO denotes 30\,s PAC timeout.
\end{table}

\begin{table}[!htbp]
\centering
\caption{\textbf{Sampling performance on the tomography matrix.} Six-arm benchmark on \texttt{MathWorks/tomography} ($32$ interleaved rounds, cross-batch projected cost $t_{1\%}^{\mathrm{batch}}$). On the \texttt{unit} variant, \wfsis{} reweights $0$ edges and runs the same proposal as \wfgone{}, so the ratio reflects random stream variation; on the weighted \texttt{abs} variant, open-loop \wfsis{} exhibits up to $22\times$ dispersion across independent runs. In $<\mathrm{LB}\,(\downarrow)$, $0/32$ means every batch cleared the certified lower bound and $32/32$ indicates all batches fell below it.}
\label{tab:app-tomo}
\footnotesize
\setlength{\tabcolsep}{2.0pt}
\begin{tabular}{@{}llrrr@{\hspace{6pt}}rrrl@{}}
\toprule
Variant $[\mathrm{LB}, \mathrm{UB}]$ & Method & $t_{1\%}^{\mathrm{batch}}$ (s) & $\mathrm{CV}^2_{\mathrm{batch}}$ & $\log\bar{Z}$ & $<\mathrm{LB}\,(\downarrow)$ & Max Sh. & ESS\% & Ratio vs.\ WF [95\% CI] \\
\midrule
\texttt{unit} & \textbf{\wfsis{}} ($0$ rewt) & \textbf{8.95} & 0.0003 & 788.452 & 0/32 & 3.30\% & 93.9 & $1.00\times$ (ref; eq.\ $\gamma{=}1$) \\
$[784.7, 898.1]$ & \wfgone{} & 15.9 & 0.0006 & 788.445 & 0/32 & 3.26\% & 93.7 & $1.77\times$ [0.96, 3.73] \\
 & \wfhyb{} & 17.9 & 0.0006 & 788.454 & 0/32 & 3.26\% & 93.9 & $2.00\times$ [0.93, 4.69] \\
 & \wfgthree{} & 1{,}043 & 0.0226 & 788.469 & 0/32 & 4.45\% & 23.9 & $116\times$ [46.2, 280] \\
 & Bethe-Twisted SMC & 2{,}568 & 0.0428 & 788.471 & 0/32 & 4.62\% & --- & $287\times$ [139, 610] \\
 & AWF (official) & 48{,}678 & 0.8368 & 787.756 & 0/32 & 11.4\% & --- & $5{,}436\times$ [2{,}639, 12{,}410] \\
\midrule
\texttt{abs} & \textbf{\wfsis{}} ($2$ rewt) & 20{,}279 & 0.3533 & 2966.035 & 0/32 & 8.41\% & 1.84 & $1.00\times$ (ref; see text) \\
$[2963.2, 3034.8]$ & \textbf{Bethe-Twisted SMC} & 38{,}576 & 0.4475 & 2966.729 & 0/32 & 10.3\% & --- & $1.90\times$ [0.67, 3.98] \\
 & \wfgone{} & 201{,}132 & 2.3735 & 2965.914 & 0/32 & 28.3\% & 0.32 & $9.92\times$ [0.56, 20.7] \\
 & \wfgthree{} & 381{,}185 & 6.2027 & 2965.967 & 5/32 & 42.6\% & 0.12 & $18.8\times$ [3.95, 39.6] \\
 & \wfhyb{} ($\gamma{=}0.5$ fb) & 541{,}512 & 10.102 & 2953.921 & 32/32 & 50.7\% & 0.08 & $26.7\times$ [9.39, 67.2] \\
 & AWF (official) & 2{,}556{,}950 & 32.000 & 2935.714 & 32/32 & 100.0\% & --- & $126\times$ [20.1, 200] \\
\bottomrule
\end{tabular}
\end{table}
\FloatBarrier

\subsection{Wavefront SIS and DeepNIS on Moderate-Sized Matrices}
\label{app:deepnis-boundary}

To compare \wfsis{} directly against DeepNIS \citep{harviainen2024deepnis} without confounding with closed-loop SMC, \Cref{tab:app-deepnis-boundary} runs $12$ interleaved single-core rounds across $16$ moderate-scale active cores ($n{=}32$--$250$), evaluating \wfsis{} ($K{=}12$, $0.0$ replay error), equal-backend Local Sinkhorn, and both audited (const-ref, $\mathrm{EPS}{=}0$) and verbatim official DeepNIS.
Across the $13$ SuiteSparse matrices, \wfsis{} outperforms DeepNIS on $9/11$ finite comparisons while DeepNIS produces zero valid completions on two additional SuiteSparse cores (\texttt{gre\_115\_u}, \texttt{gre\_115\_w}) and on \texttt{irred\_d3\_n250\_u}.
DeepNIS is faster on the two compact weighted blocks ($m_c \le 48$: \texttt{bcsstk01\_w}, \texttt{steam3\_w}) and on the two narrow-band/grid graphs via its $J{=}16$ exact-DP table, especially when its $0.47$--$0.95$\,s initialization is amortized.
Subtracting initialization time, sampling-only gains remain substantial on binary sparse cores ($9/10$ finite, CI strictly above $1$), while across all $11$ finite SuiteSparse cores the no-init CI spans~$1$ due to the two compact weighted blocks.

\begin{table}[!ht]
\centering
\caption{\textbf{Wavefront SIS, Local Sinkhorn, and DeepNIS on moderate-sized matrices.} Direct single-core interleaved comparison ($R{=}12$ rounds, $S{\in}\{128,256\}$) across $16$ active cores ($n{=}32$--$250$). Values report total pooled $t_{1\%}^{\mathrm{ESS}}$ (ratio vs.\ \wfsis{}, $>1$ favors \wfsis{}); FAIL denotes $0\%$ valid completions across all $12$ rounds. Local Sinkhorn aggregates include all $13$ SuiteSparse (or $16$ total) instances, whereas DeepNIS aggregates exclude zero-completion instances (leaving $11$ and $13$ finite comparisons, respectively) and also report sampling-only (no-init) sensitivity.}
\label{tab:app-deepnis-boundary}
\footnotesize
\renewcommand{\arraystretch}{0.95}
\setlength{\tabcolsep}{2.4pt}
\begin{tabular}{@{}lrrrrrrr@{}}
\toprule
Matrix & $n$ & $m_c$ & \wfsis{} (ESS\%) & Local Sinkh.\ & DeepNIS (Audited) & DeepNIS (Official) & DN $p_{\mathrm{match}}$ \\
\midrule
\texttt{ibm32\_u} & 32 & 24 & \textbf{20.3\,ms} (97.5\%) & 113\,ms (5.58$\times$) & 5.26\,s (260$\times$) & 7.91\,s (391$\times$) & 3.6\% \\
\texttt{bcspwr01\_u} & 39 & 28 & 346\,ms (63.5\%) & \textbf{300\,ms} (0.87$\times$) & 1.90\,s (5.49$\times$) & 2.00\,s (5.77$\times$) & 6.4\% \\
\texttt{bcsstk01\_u} & 48 & 48 & \textbf{464\,ms} (85.0\%) & 601\,ms (1.30$\times$) & 2.42\,s (5.23$\times$) & 2.23\,s (4.81$\times$) & 17.7\% \\
\texttt{curtis54\_u} & 54 & 54 & \textbf{1.40\,s} (56.0\%) & 1.65\,s (1.18$\times$) & 3.60\,s (2.57$\times$) & 4.21\,s (3.01$\times$) & 9.5\% \\
\texttt{will57\_u} & 57 & 49 & \textbf{980\,ms} (53.8\%) & 1.14\,s (1.16$\times$) & 1.33\,s (1.35$\times$) & 1.44\,s (1.47$\times$) & 28.4\% \\
\texttt{can\_61\_u} & 61 & 61 & \textbf{516\,ms} (85.1\%) & 899\,ms (1.74$\times$) & 3.02\,s (5.86$\times$) & 3.52\,s (6.82$\times$) & 19.2\% \\
\texttt{dwt\_87\_u} & 87 & 79 & \textbf{1.22\,s} (71.6\%) & 3.01\,s (2.47$\times$) & 42.4\,s (34.8$\times$) & 89.9\,s (73.8$\times$) & 1.6\% \\
\texttt{gre\_115\_u} & 115 & 91 & \textbf{2.27\,s} (57.9\%) & 3.16\,s (1.39$\times$) & FAIL (0\%) & FAIL (0\%) & 0.0\% \\
\texttt{can\_144\_u} & 144 & 144 & \textbf{4.34\,s} (61.4\%) & 6.06\,s (1.39$\times$) & 70.6\,s (16.3$\times$) & 85.3\,s (19.6$\times$) & 1.4\% \\
\texttt{dwt\_193\_u} & 193 & 193 & \textbf{1.34\,s} (94.6\%) & 2.67\,s (2.00$\times$) & 182\,s (136$\times$) & 493\,s (369$\times$) & 3.3\% \\
\midrule
\texttt{bcsstk01\_w} & 48 & 48 & 2.64\,s (42.4\%) & 70.6\,s (26.8$\times$) & \textbf{733\,ms} (0.28$\times$) & 786\,ms (0.30$\times$) & 71.2\% \\
\texttt{steam3\_w} & 80 & 40 & 1.44\,s (30.0\%) & 1.65\,s (1.14$\times$) & \textbf{668\,ms} (0.46$\times$) & 670\,ms (0.46$\times$) & 99.9\% \\
\texttt{gre\_115\_w} & 115 & 91 & \textbf{20.1\,s} (9.3\%) & 1{,}536\,s (76.5$\times$) & FAIL (0\%) & FAIL (0\%) & 0.0\% \\
\midrule
\texttt{banded\_n100\_ln1.0} & 100 & 100 & 30.1\,s (6.4\%) & 253\,s (8.40$\times$) & \textbf{1.66\,s} (0.06$\times$) & 1.68\,s (0.06$\times$) & 100.0\% \\
\texttt{grid\_16x16\_w\_ln1.0} & 128 & 124 & 880\,s (0.5\%) & 444\,s (0.50$\times$) & 164\,s (0.19$\times$) & \textbf{91.5\,s} (0.10$\times$) & 39.3\% \\
\texttt{irred\_d3\_n250\_u} & 250 & 250 & \textbf{5.09\,s} (60.8\%) & 49.3\,s (9.68$\times$) & FAIL (0\%) & FAIL (0\%) & 0.0\% \\
\midrule
\multicolumn{4}{@{}l}{\textbf{SuiteSparse Finite Gmean} ($11/13$; 2 DN fail)} & \textbf{2.66$\times$} [1.42, 5.66] & \textbf{6.83$\times$} [1.99, 23.6] & \textbf{8.79$\times$} [2.23, 35.3] & --- \\
\multicolumn{4}{@{}l}{\quad \emph{Sampling-only / no-init} ($11/13$; 2 DN fail)} & \textbf{2.66$\times$} [1.43, 5.66] & 3.89$\times$ [0.68, 19.8] & 5.19$\times$ [0.84, 29.7] & --- \\
\multicolumn{4}{@{}l}{\quad \emph{Binary finite, no-init} ($9/10$; 1 DN fail)} & \textbf{1.65$\times$} [1.25, 2.31] & \textbf{11.4$\times$} [3.84, 38.9] & \textbf{15.6$\times$} [4.46, 63.0] & --- \\
\multicolumn{4}{@{}l}{\textbf{All Finite Gmean} ($13/16$; 3 DN fail)} & \textbf{2.79$\times$} [1.52, 5.49] & 3.57$\times$ [0.96, 13.5] & 4.23$\times$ [0.99, 19.1] & --- \\
\multicolumn{4}{@{}l}{\quad \emph{Sampling-only / no-init} ($13/16$; 3 DN fail)} & \textbf{2.80$\times$} [1.52, 5.50] & 2.10$\times$ [0.39, 10.7] & 2.57$\times$ [0.43, 15.1] & --- \\
\bottomrule
\end{tabular}
\end{table}
\FloatBarrier

\end{document}